\documentclass[10pt,twocolumn,letterpaper]{article}

\usepackage[pagenumbers]{cvpr} 

\usepackage{graphicx}
\usepackage{amsmath,amssymb,bm}
\usepackage{amsthm}
\newtheorem{proposition}{Proposition}
\usepackage{booktabs}
\usepackage{subcaption}
\usepackage{multirow}
\usepackage{xcolor}
\usepackage{tikz}
\usetikzlibrary{positioning,calc,arrows.meta}
\usepackage{siunitx}
\graphicspath{{figures/}}

\newcommand{\pmsd}[2]{$#1${\scriptsize$\,\pm\,#2$}}

\usepackage{placeins}
\usetikzlibrary{fit,backgrounds}

\definecolor{cvprblue}{rgb}{0.21,0.49,0.74}
\usepackage[pagebackref,breaklinks,colorlinks,allcolors=cvprblue]{hyperref}
\usepackage[capitalize]{cleveref}

\newcommand{\nBestEnsC}{0.819}
\newcommand{\nBestEnsS}{0.677}
\newcommand{\nBestImitC}{0.745}
\newcommand{\nBestImitS}{0.632}
\newcommand{\nBestViewC}{0.788}
\newcommand{\nBestViewS}{0.665}
\newcommand{\nBlockC}{0.878}

\newcommand{\nBlockDistHiS}{0.64}

\newcommand{\nBlockDistLoS}{0.59}

\newcommand{\nBlockGainCIS}{[+0.046, +0.122]}
\newcommand{\nBlockGainS}{0.083}

\newcommand{\nBlockS}{0.803}

\newcommand{\nBreakEvenC}{0.59}
\newcommand{\nBreakEvenS}{0.54}
\newcommand{\nEnsSigC}{six of the nine}
\newcommand{\nEnsSigS}{all nine}
\newcommand{\nFactorCorrC}{+0.82}
\newcommand{\nFactorCorrS}{+0.83}
\newcommand{\nFigMissC}{4}

\newcommand{\nFigRho}{+0.33}
\newcommand{\nFigRhoC}{+0.37}
\newcommand{\nGainC}{0.057}
\newcommand{\nGainCIC}{[\ensuremath{-}0.000, +0.121]}
\newcommand{\nGainCIS}{[+0.044, +0.100]}
\newcommand{\nGainS}{0.072}
\newcommand{\nGapGainC}{0.041}
\newcommand{\nGapGainCIC}{[\ensuremath{-}0.010, +0.099]}
\newcommand{\nGapGainCIS}{[+0.028, +0.084]}
\newcommand{\nGapGainS}{0.056}

\newcommand{\nHardC}{0.829}
\newcommand{\nHardDiffC}{+0.019}
\newcommand{\nHardDiffS}{+0.007}
\newcommand{\nHardS}{0.742}

\newcommand{\nImitGapHiC}{0.170}
\newcommand{\nImitGapHiS}{0.130}
\newcommand{\nImitGapLoC}{0.102}
\newcommand{\nImitGapLoS}{0.117}

\newcommand{\nKeptC}{27\%}
\newcommand{\nKeptS}{31\%}

\newcommand{\nMatchedGain}{0.065}
\newcommand{\nMatchedGainCI}{[+0.013, +0.126]}
\newcommand{\nMatchedN}{61}
\newcommand{\nMatchedU}{0.742}
\newcommand{\nMatchedW}{0.808}

\newcommand{\nNEnsC}{nine}
\newcommand{\nNEnsS}{nine}
\newcommand{\nNoTeachC}{0.725}
\newcommand{\nNoTeachS}{0.647}
\newcommand{\nNoiseCostC}{0.027}
\newcommand{\nNoiseCostS}{0.014}

\newcommand{\nOnbArithGainCIS}{[+0.002, +0.086]}
\newcommand{\nOnbArithGainS}{0.041}

\newcommand{\nOnbGainC}{0.040}
\newcommand{\nOnbGainCIC}{[\ensuremath{-}0.058, +0.156]}
\newcommand{\nOnbGainCIS}{[\ensuremath{-}0.000, +0.089]}
\newcommand{\nOnbGainS}{0.042}

\newcommand{\nOnbMeanGainCIS}{[\ensuremath{-}0.007, +0.049]}
\newcommand{\nOnbMeanGainS}{0.021}

\newcommand{\nOracleC}{0.908}

\newcommand{\nOraclePickS}{71.9\%}
\newcommand{\nOracleS}{0.789}
\newcommand{\nOracleShareC}{48\%}
\newcommand{\nOracleShareS}{65\%}
\newcommand{\nPermC}{0.773}
\newcommand{\nPermS}{0.657}
\newcommand{\nPickC}{54.2\%}
\newcommand{\nPickFixed}{32.8\%}
\newcommand{\nPickS}{55.3\%}
\newcommand{\nResidDepthC}{+0.21}
\newcommand{\nResidDepthS}{+0.23}
\newcommand{\nResidWearC}{+0.04}
\newcommand{\nResidWearS}{+0.11}
\newcommand{\nRhoDisagree}{+0.29}

\newcommand{\nRhoDisagreeRangeC}{+0.16 to +0.60}

\newcommand{\nRhoWear}{+0.52}
\newcommand{\nShareA}{39\%}
\newcommand{\nShareAC}{38\%}
\newcommand{\nShareB}{33\%}
\newcommand{\nShareBC}{36\%}
\newcommand{\nShareC}{28\%}
\newcommand{\nShareCC}{26\%}

\newcommand{\nSizeEightS}{0.042}

\newcommand{\nSizeMaxS}{0.072}
\newcommand{\nSizesC}{$+0.030$, $+0.039$, $+0.049$, $+0.057$}
\newcommand{\nSizesS}{$+0.042$, $+0.050$, $+0.057$, $+0.068$, $+0.072$}

\newcommand{\nStabBRelCIS}{[0.53, 0.76]}
\newcommand{\nStabBRelS}{0.67}
\newcommand{\nStabTAgreeC}{70\%}
\newcommand{\nStabTAgreeS}{63\%}

\newcommand{\nStabTNullC}{34\%}
\newcommand{\nStabTNullS}{34\%}

\newcommand{\nStabTPS}{{<}0.001}

\newcommand{\nStabTRelC}{0.85}
\newcommand{\nStabTRelCIC}{[0.65, 0.95]}
\newcommand{\nStabTRelCIS}{[0.67, 0.85]}
\newcommand{\nStabTRelS}{0.78}
\newcommand{\nStackC}{0.690}
\newcommand{\nStackCIC}{[+0.069, +0.249]}
\newcommand{\nStackCIS}{[+0.063, +0.169]}
\newcommand{\nStackDiffC}{+0.157}
\newcommand{\nStackDiffS}{+0.111}
\newcommand{\nStackS}{0.638}

\newcommand{\nStkGapHiC}{+0.105}

\newcommand{\nStkGapLoC}{+0.094}

\newcommand{\nStkMaxBehindS}{0.054}
\newcommand{\nStkNC}{10}
\newcommand{\nStkNS}{66}
\newcommand{\nStreamDiffC}{0.001}

\newcommand{\nTauHiC}{0.847}
\newcommand{\nTauHiS}{0.750}
\newcommand{\nTauLoC}{0.840}
\newcommand{\nTauLoS}{0.743}
\newcommand{\nTeachEffC}{\ensuremath{-}0.038}

\newcommand{\nTeachEffS}{\ensuremath{-}0.016}
\newcommand{\nTeachHiC}{0.756}
\newcommand{\nTeachHiS}{0.896}
\newcommand{\nTeachLoC}{0.696}
\newcommand{\nTeachLoS}{0.853}
\newcommand{\nUnifC}{0.790}
\newcommand{\nUnifS}{0.677}
\newcommand{\nWC}{0.847}
\newcommand{\nWS}{0.749}
\newcommand{\nWearRefC}{0.84}
\newcommand{\nWearRefS}{0.93}
\newcommand{\nCorCovC}{8.3\%}
\newcommand{\nCorCovS}{4.7\%}
\newcommand{\nCorCovTightC}{28\%}
\newcommand{\nCorCovTightS}{25\%}
\newcommand{\nCorLowWearC}{58\%}
\newcommand{\nCorLowWearS}{54\%}
\newcommand{\nCorMarginC}{1.29}
\newcommand{\nCorMarginS}{1.42}

\newcommand{\nCorSharedConsC}{+0.20}

\newcommand{\nCorSharedWearC}{+0.04}

\newcommand{\nCorSignalConsS}{0.22}

\newcommand{\nCorSignalWearS}{0.59}
\newcommand{\nCorSpreadC}{0.18}
\newcommand{\nCorSpreadNullC}{0.13}
\newcommand{\nCorSpreadNullS}{0.13}
\newcommand{\nCorSpreadS}{0.20}
\newcommand{\nCorTopConsC}{57\%}
\newcommand{\nCorTopConsS}{56\%}
\newcommand{\nCorTopWearC}{81\%}
\newcommand{\nCorTopWearS}{91\%}

\def\confName{CVPR}
\def\confYear{2027}

\title{Warrant: The Wearable as Judge for Depth-Based Stress and Craving Sensing}

\author{Harshit Sharma\\
Arizona State University\\
{\tt\small hsharm62@asu.edu}
\and
Asif Salekin\\
Arizona State University\\
{\tt\small asif.salekin@asu.edu}
}

\begin{document}
\maketitle

\begin{abstract}
Depth cameras could monitor stress and craving in people recovering from opioid use disorder (OUD), in inpatient care and at home, without identifiable color video or a worn sensor. The task is hard: internal-state effects are subtle and person-dependent, while body shape and position dominate each frame. On a new synchronized depth--wrist corpus of 71 participants (22 with OUD, 49 controls), frozen depth models from different pretraining families detect both states but disagree: the best model varies across people, and depth alone cannot select it. A wrist sensor can be worn during enrollment but not at deployment, making it privileged information, yet distilling its predictions into depth does not help: all six distillation methods we test score below the best depth model they distill into. We introduce \textsc{Warrant}, which uses the wearable as a judge instead. During one unlabeled enrollment block, it weights each frozen depth model by how closely its ranking of the person's windows matches the wearable's. Enrollment is closed-form and training-free; deployment uses depth alone. We show that, under independent sensor errors, each model's agreement with the wearable is its agreement with the true state times a shared factor, so a weaker wearable shrinks the weights without reordering them in expectation. \textsc{Warrant} reaches \nWS{} AUC for stress and \nWC{} for craving, outperforming all six distillation methods on both tasks and all \nNEnsS{} ensemble baselines for stress.

\end{abstract}

\section{Introduction}
\label{sec:intro}

\begin{figure}[]
  \centering
  \includegraphics[width=0.8\columnwidth]{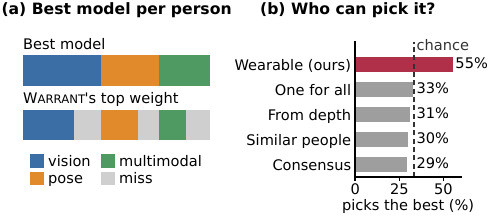}
    \caption{\textbf{The best depth model depends on the person, and only the wearable can tell
    which.} \textbf{(a)} Stress participants, one per column (first seed). Top: each person's best
    model. Bottom: the model \textsc{Warrant} weights most; gray marks a miss. \textbf{(b)} How often
    each source of weights picks the person's best model, over all draws and seeds
    (\cref{tab:substitutes}).}
  \label{fig:teaser}
\end{figure}

Early recovery from opioid use disorder (OUD) carries acute risk. In one inpatient cohort, 80\% of patients lapsed within a month of discharge \cite{smyth2010lapse}, and lost tolerance can make a post-detoxification lapse fatal \cite{strang2003loss}. Craving is among the most common reasons patients give for lapsing \cite{ducray2012situational}. It fluctuates across hours and days \cite{chirokoff2023craving,grunevski2024predictive}, rises in the hours before opioid use \cite{preston2018before}, and, when triggered by stress, is linked to relapse \cite{sinha2011translational}. Early in treatment, altered interoception can make these states difficult to recognize \cite{paulus2014interoception}. This motivates continuous assessment from inpatient care into the home, beyond clinic visits and occasional self-report \cite{perski2022jitai,garland2023mindfulness}.
Body movement offers a contact-free way to track these states. Stress can increase small, self-directed movements \cite{troisi2002displacement} while reducing overall body motion \cite{richer2024machine}. Opioid use and withdrawal can also alter movement \cite{rigatti2023digital}, and video and depth systems can capture such changes \cite{giakoumis2012using,aigrain2015person}. A fixed camera requires nothing to wear or remember, and such monitoring is already used on acute mental-health wards \cite{ndebele2023noncontact}. Depth cameras are especially well suited: they capture posture and movement without recording color or texture, making identity harder to recover than from color video at room scale \cite{mucha2022beyond,haque2020illuminating}.

The useful signal, however, is faint. Close-range depth methods infer stress from breathing \cite{shan2020respiratory}, but breathing estimates degrade with distance and movement \cite{kempfle2021breathing,fielding2021preliminary} and are unreliable at 8--12\,ft during free behavior. Body shape and position dominate each frame. The vision problem is to detect small changes in posture and motion over a few seconds while ignoring larger, stable differences in body shape, distance, and orientation between people and sessions.

Frozen vision models offer strong representations without a large labeled corpus, and a wrist wearable can supply \emph{privileged} information while the system is built \cite{vapnik2009new}. Requiring it for months, however, recreates the compliance burden that contact-free sensing should remove: data are lost whenever it is taken off \cite{merrill2022feasibility}. The standard solution is to distill its predictions into the depth model \cite{lopezpaz2016unifying,hoffman2016hallucination,garcia2018modality}. Here, it does not help: across six privileged and multi-teacher distillation methods, all fall below the best frozen depth model available to them, and the teacher does not improve the same student trained without it.

This reveals a model-selection bottleneck. We pair frozen encoders from three pretraining families (general vision, human pose, and multimodal) with small heads trained once on the training cohort. These depth models disagree, and the best varies across people (\cref{fig:teaser}a). No model is best for more than \nShareA{} of stress participants, so no fixed choice serves most people. Yet the preference is stable within a person: the same model wins on two disjoint halves of the person's data for \nStabTAgreeS{} of participants, versus \nStabTNullS{} by chance. No depth-only method we tested recovers it: three reliability estimators and two unsupervised ensemble methods all fail to rank a person's models (\cref{tab:substitutes,tab:comparison}), because methods reading the same frames tend to share the models' errors. This selection matters: an oracle using person-specific labels would raise stress AUC from \nUnifS{} to \nOracleS{} without changing the frozen models. The missing information is therefore not a stronger population-level representation, but which model to trust for this person.

The wearable can provide this missing information because it observes the person through a different modality, and its errors are empirically largely independent of the depth models' (\cref{sec:why}). \textsc{Warrant} therefore uses it as a \emph{judge}, not a teacher. During one short, unlabeled enrollment block, both sensors record simultaneously. \textsc{Warrant} measures how closely each depth model's ranking of the person's windows matches the wearable's, converts these agreements into person-specific weights $\pi(p)$ with a softmax, and fuses the depth predictions by weighted rank averaging. Enrollment is closed-form and requires neither labels nor per-person optimization. The wearable is then removed, and deployment uses depth alone.

The wearable need not outperform the camera: ranking models require less information than predicting labels. We show in \cref{prop:order} that, when the wearable's errors are independent of each depth model's, agreement with the wearable equals agreement with the true state times a factor shared across models. A weaker wearable therefore moves $\pi(p)$ toward uniform weighting without changing the expected ordering. The same analysis explains why the alternatives do not help: distillation asks depth to reproduce wearable errors it cannot observe, while depth-only estimates can favor models that share the estimators' errors.

We evaluate \textsc{Warrant} on a synchronized depth--wrist corpus of 71 participants (22 with OUD, 49 controls), recorded at room scale during free behavior. To our knowledge, this is the first study of room-scale depth-based stress and craving detection in this population. From depth alone, \textsc{Warrant} reaches \nWS{} AUC for stress and \nWC{} for craving. It outperforms all six distillation methods on both tasks and all \nNEnsS{} ensemble baselines for stress. The gain persists without overlapping windows and grows under task-block scoring, the unit a clinician would review.

\paragraph{Contributions.}
\begin{itemize}\itemsep1pt \parskip0pt \parsep0pt
  \item We expose a person-specific model-selection problem in room-scale depth sensing: the best frozen model is stable within a person but varies across people, and depth alone cannot identify it.
  \item We introduce \textsc{Warrant}, a closed-form method that uses a privileged sensor as a judge during unlabeled enrollment rather than as a teacher during training, and show when wearable agreement preserves model ordering and why depth-only selection fails (\cref{prop:order}).
  \item We contribute a synchronized depth--wrist corpus of 71 participants, labeled for stress in all participants and craving in those with OUD, \emph{to be released with fixed splits under a data-use agreement}. We benchmark ten frozen encoders, eight readouts per encoder, and fifteen comparison methods.
\end{itemize}

\section{Related Work}
\label{sec:related}

\paragraph{Privileged information and cross-modal distillation.}
Learning using privileged information \cite{vapnik2009new} trains with a signal that is missing
at test time. Generalized distillation \cite{lopezpaz2016unifying} made the teacher's soft
predictions the standard way to pass on that signal. In vision, the privileged signal is often
another modality. Examples include hallucinating depth features from RGB
\cite{hoffman2016hallucination}, transferring supervision across modalities
\cite{gupta2016crossmodal}, and distilling depth and flow streams into an RGB action model
\cite{garcia2018modality}. Multi-teacher methods differ mainly in
how they weight teachers \cite{ullah2025improving,peng2026datw}. Others transfer representations
instead of predictions \cite{chen2026comodo,aslam2024mtpkdot}. The closest setting to ours
distills a wrist electrodermal sensor into a thermal camera for stress
\cite{xiao2023thermastrain}. All of these methods use the privileged sensor during training, as
a source of labels or representations. We use it after training to decide which deployed model
to believe.

\paragraph{Combining predictors without labels.}
Fixed rules average probabilities or ranks \cite{kittler1998combining,ho1994decision,
cormack2009rrf}. Dynamic classifier selection estimates how competent each model is near a query,
from local accuracy \cite{woods1997ola}, from oracle agreement among neighbors
\cite{ko2008knora}, or with a learned meta-model \cite{cruz2015metades}. Other work estimates
accuracy from unlabeled data, using agreement between classifiers
\cite{platanios2014estimating,baek2022agreement} or confidence thresholds \cite{garg2022atc}.
Unsupervised ensemble methods are the closest idea. They weight predictors from the covariance
of their outputs alone \cite{dawid1979maximum,parisi2014ranking,ahsen2019unsupervised}, assuming
the predictors' errors are conditionally independent given the class, the same assumption behind
co-training \cite{blum1998cotraining}. 
Our setting differs in two ways. Here, competence depends on the person, so estimates built from other participants transfer poorly, and depth models that watch the same body make correlated errors, so they cannot rank one another; an independent second sensor supplies the reference this needs (\cref{prop:order}).
Transductive personalization
\cite{sangineto2014we,chu2017selective,zheng2016personalizing} adapts one model to a new person.
We choose between several frozen models and adapt none.

\paragraph{Depth sensing of internal state.} Depth is used in clinical spaces because it carries less identity than color video \cite{haque2020illuminating,mucha2022beyond,chou2018privacy}. Unlike ours, prior depth-based stress sensing reads breathing at close range \cite{shan2020respiratory}; we found no depth work on craving. The supplementary extends this section.


\section{A Depth Corpus of Stress and Craving}
\label{sec:dataset}

The corpus is a contribution of this paper. To our knowledge, no comparable depth recordings of stress and craving have been available before (\cref{tab:dataset}). Multimodal stress datasets record color video of the face at close range \cite{sabour2021ubfc,chaptoukaev2023stressid} or upper-body posture during desk work \cite{koldijk2014swell}; none record full-body depth of a standing person at room scale, and none label craving (\cref{tab:dataset}). We will make the corpus available to researchers through gated access under a data-use agreement.

\paragraph{Cohort and protocol.} The recordings come from a longitudinal study run over several years under one protocol, adapted from laboratory studies in which controlled stress exposure elicits craving-related responses \cite{sinha2000psychological,fox2008enhanced,sinha2009modeling}. The study was approved by the institutional review board, and all participants gave informed consent. Twenty-two participants with OUD and 49 controls stood 8--12\,ft from a display in a private room; participants who could not stand for long were seated. A fixed Intel RealSense D435i depth camera recorded them, and an Empatica E4 band on each wrist recorded physiology. We use only the depth video and the wrist accelerometer; the deployed system uses no color video (\cref{sec:representation}). Each session starts with non-stress blocks that set a personal baseline: a calm video, counting aloud from 0 to 59 \cite{tumanova2019autonomic}, and a neutral question-and-answer block about the date, the day, and similar basic facts. It then runs four stress tasks \cite{almazrouei2023method}: a passive block of stress-inducing film clips \cite{schaefer2010assessing}, a Stroop task with increasing speed \cite{tulen1989characterization}, serial subtraction of 17 from 1000 with restarts on error as in the Trier Social Stress Test \cite{kirschbaum1993trier}, and describing a recent negative personal experience. Participants could decline any task. Rest blocks precede stress blocks, as in related protocols, so lingering stress responses cannot leak into rest \cite{brouwer2014sing,iqbal2022stress,herborn2015skin}.

\paragraph{Labels.}
Stress labels come from validated elicitation conditions, as is standard in stress-sensing research \cite{kirschbaum1993trier,schmidt2018wesad,menghini2019stressing}: baseline blocks are labeled negative, and stress blocks positive. We do not collect ratings during the one- to three-minute tasks because doing so would interrupt them, and asking participants to name their feelings can reduce the arousal being measured \cite{torre2018putting}. Craving, however, is subjective and cannot be defined by the task condition, so participants with OUD reported after each block whether they experienced craving \cite{carreiro2016wearable}. Stress is never used as a proxy for craving. Each post-block rating applies to the preceding block, so all windows from that block share its rating.

\paragraph{Evaluation data.}
Windows are 30\,s long with a 15\,s stride and are paired across the two sensors (\cref{tab:dataset}). The 22 participants with OUD are part of the stress cohort and keep the same folds for craving. The tasks differ threefold in size and have opposite class balance, so we never pool them.

\begin{table}[]
  \centering
  \footnotesize
  \setlength{\tabcolsep}{3pt}
  \begin{tabular*}{\linewidth}{@{\extracolsep{\fill}}l>{\raggedright\arraybackslash}p{2.8cm}ccc@{}}
    \toprule
    \textbf{Dataset} & \textbf{View} & \textbf{Wrist} & \textbf{Labels} & \textbf{N} \\
    \midrule
    SWELL-KW \cite{koldijk2014swell}        & seated, desk (Kinect)       & --         & stress          & 25 \\
    UBFC-Phys \cite{sabour2021ubfc}         & face, color                & \checkmark & stress          & 56 \\
    StressID \cite{chaptoukaev2023stressid} & face, color                & --         & stress          & 65 \\
    \textbf{Ours}                           & full body, depth, 8--12\,ft & \checkmark & stress, craving & 71 \\
    \bottomrule
  \end{tabular*}

  \vspace{6pt}
  \begin{tabular*}{\linewidth}{@{\extracolsep{\fill}}lrr@{}}
    \toprule
     & \textbf{Stress} & \textbf{Craving} \\
    \midrule
    Participants (OUD / controls)  & 71 (22 / 49) & 22 (22 / --) \\
    Paired depth\,+\,wrist windows & 3{,}608      & 1{,}092 \\
    Windows per participant        & 52 (14--103) & 50 (21--66) \\
    Positive rate                  & 0.790        & 0.457 \\
    Evaluation                     & GroupKFold-5 & LOSO-10 \\
    \bottomrule
  \end{tabular*}
  \caption{\textbf{Our corpus against public stress datasets} (top) \textbf{and its evaluation statistics} (bottom). Windows are 30\,s with a 15\,s stride. Craving is rated only by participants with OUD, who are all part of the stress cohort and keep the same folds.}
  \label{tab:dataset}
\end{table}

\section{Depth-Only Inputs and Frozen Models}
\label{sec:representation}

\begin{figure}[]
  \centering
  \includegraphics[width=0.88\linewidth]{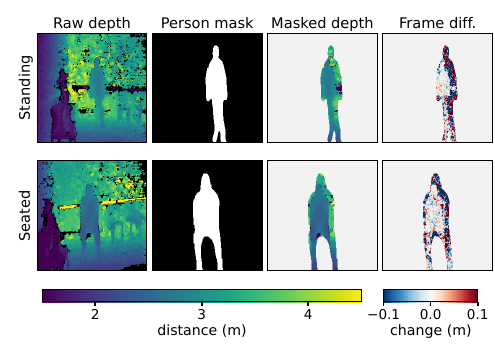}
    \caption{\textbf{Depth-model inputs.} Cropped frames from standing and seated participants. Raw depth includes the room; a depth-only mask isolates the person. The models read the masked depth (posture, orientation, distance) and its difference to the previous frame at 5\,Hz (movement; red: away from the camera, blue: toward it). Depth records shape and distance but not color or texture.}
  \label{fig:depth-streams}
\end{figure}

Room-scale depth contains much more than the subtle changes of interest: the surrounding room, stable body shape, and each person’s position. Before applying the frozen encoders, we reduce these sources of variation by isolating the person, representing posture and movement separately, and subtracting a per-person baseline.

\paragraph{Depth-only person segmentation.} Raw depth captures the entire room, so we first isolate the person (\cref{fig:depth-streams}). Off-the-shelf detectors require color, which the deployed system does not use, and fail on depth alone. We therefore train a small U-Net to segment people from depth, supervised by masks that YOLO\,+\,SAM\,2 produce on color video and by no stress or craving label. At deployment, the U-Net uses depth alone, including for participants the color detector missed. Color video only trains this segmenter; it never reaches the deployed system or any stress or craving model.

\paragraph{Complementary streams and frozen models.} Masked depth yields two streams (\cref{fig:depth-streams}): depth itself captures posture, orientation and distance, and the difference between consecutive frames captures movement. A frozen pretrained encoder embeds each frame. Each 30\,s window has 150 frames at 5\,Hz, of which we keep 75 by uniform sampling \cite{wang2016tsn}, and a small temporal head turns them into one score per window. We never fine-tune the encoders, so the models differ only through their pretraining. We keep one model from each of three families, general vision, human pose, and multimodal (\cref{sec:models}), so \textsc{Warrant} has genuinely different models to weight for each person.

\paragraph{Label-free participant centering.} Stable body shape and position can swamp the small changes that stress and craving produce. We therefore subtract a per-participant reference from every depth and wearable representation before any model reads it. The reference needs 24 unlabeled windows, about six minutes. Per-person calibration is standard in stress sensing, because generic models transfer poorly between people \cite{nkurikiyeyezu2020effect,bolpagni2024personalized}, and laboratory protocols already pair a rest period with a stressor \cite{kirschbaum1993trier,xu2015cluster,schmidt2018wesad}. Ours uses no labels and is applied identically to every method, so no method in this paper, including the baselines, is a cold-start detector. The same block provides both this reference and \textsc{Warrant}'s enrollment windows, so enrollment takes six minutes in total.

\section{Method}
\label{sec:method}

\begin{figure}[h!]
  \centering
  \includegraphics[width=\linewidth]{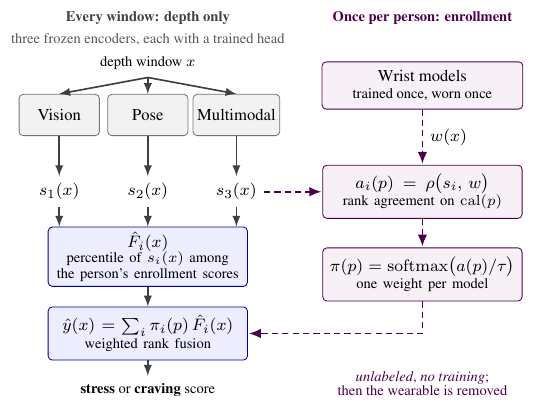}
  \caption{\textbf{\textsc{Warrant}.} Three frozen depth models score each window (left, solid arrows). During one unlabeled enrollment block (right, dashed), each model's agreement $a_i(p)$ with a wrist wearable sets one weight per model. The wearable is then removed. At deployment, each depth score becomes a percentile within the person's enrollment scores, and the percentiles are averaged with the weights $\pi(p)$. No model is trained or fitted per person.}
  \label{fig:method}
\end{figure}

\paragraph{Setting.} \Cref{fig:method} summarizes \textsc{Warrant}. We have $K$ frozen depth models and a wrist sensor with three frozen models. Each participant $p$ completes one short \emph{enrollment} (right): a 24-window unlabeled block $\mathrm{cal}(p)$, recorded with both sensors and also used to center the representations (\cref{sec:representation}). Enrollment is inference only: it uses no labels and trains, fine-tunes, or fits no model for $p$. The wearable is then removed; deployment uses depth alone (left). This setting reflects three properties of room-scale stress and craving sensing: the signal is weak and person-dependent, so the best frozen model varies across people (\cref{sec:why}); a wearable is practical briefly but not for months \cite{merrill2022feasibility}; and person-specific labels are unavailable because monitoring is meant to replace continuous self-report. We write $s_i(x)$ for depth model $i$'s positive-class score on window $x$, and $w(x)$ for the wearable score.

\subsection{Weights from Wearable Agreement}
\label{sec:prior}

For each depth model, \textsc{Warrant} compares its ranking of the enrollment windows with the wearable's:
\begin{equation}
  \begin{aligned}
  a_i(p) &= \rho\big(\{s_i(x)\}_{x\in\mathrm{cal}(p)},\,\{w(x)\}_{x\in\mathrm{cal}(p)}\big),\\
  \pi(p) &= \mathrm{softmax}\big(a(p)/\tau\big).
  \end{aligned}
  \label{eq:trust}
\end{equation}
Here $\rho$ is Spearman's rank correlation, $a(p)=(a_1(p),\dots,a_K(p))$, $w(x)$ is the mean rank of the three wrist models' scores over $\mathrm{cal}(p)$, and $\tau=0.15$ is selected on validation and fixed across tasks (sensitivity in the supplementary). Because $\rho$ compares rankings, the two sensors' scores need not share a scale. The result is $K$ person-specific weights, computed from unlabeled windows with no per-person learned parameters.

\subsection{Per-Person Rank Fusion}
\label{sec:fusion}

The enrollment scores also define a fixed reference distribution for each model. For a new window $x$, each model converts its score to a percentile of this distribution, and \textsc{Warrant} averages the percentiles using $\pi(p)$:
\begin{equation}
  \begin{aligned}
  \hat F_i(x) &= \frac{1}{|\mathrm{cal}(p)|}\sum_{x'\in\mathrm{cal}(p)}
     \mathbb{1}\big[s_i(x')\le s_i(x)\big],\\
  \hat y(x) &= \textstyle\sum_{i=1}^{K}\pi_i(p)\,\hat F_i(x).
  \end{aligned}
  \label{eq:route}
\end{equation}
$\hat y(x)\in[0,1]$ locates the window within the person's own distribution; it is not a calibrated probability. With uniform weights, \cref{eq:route} is the Borda count \cite{ho1994decision}, a standard rule for combining models whose scores are on different scales \cite{kittler1998combining,cormack2009rrf}; only the person-specific weights are new. Because the reference is fixed, each score depends only on the current window and a buffer of $K\times|\mathrm{cal}(p)|$ enrollment scores, so later windows never revise it. Using all of the person's scored windows as the reference instead, which is possible only offline, changes AUC by at most \nStreamDiffC{}. The whole method is \cref{eq:trust,eq:route}.

\subsection{Why Wearable Agreement Ranks the Models}
\label{sec:why-theory}

The wearable need not outperform depth; it needs only enough independent state signal to rank the depth models. For craving, the wearable is no stronger than the fused depth models (\cref{sec:models}), yet using it to rank them still improves the fusion. The following result explains why. Below, $y$ is the person's state on each window of $\mathrm{cal}(p)$, and $r(\cdot,\cdot)$ is Pearson's correlation over those windows; applied to ranks it equals Spearman's $\rho$, so $a_i(p)=r(s_i,w)$ with $s_i$ and $w$ replaced by their ranks.

\begin{proposition}
\label{prop:order}
Fix a participant with $\mathrm{Var}(y)>0$ over $\mathrm{cal}(p)$. For a depth score $s_i$ and the wearable score $w$,
\begin{equation}
  \begin{aligned}
  r(s_i,w) = {}& r(s_i,y)\,r(w,y)\\
   &+ r(s_i,w\,|\,y)\sqrt{\big(1-r(s_i,y)^2\big)\big(1-r(w,y)^2\big)},
  \end{aligned}
  \label{eq:partial}
\end{equation}
where $r(s_i,w\,|\,y)$ is the correlation between the parts of $s_i$ and $w$ that $y$ does not explain. If these residuals are uncorrelated, then
\begin{equation}
  r(s_i,w) = r(s_i,y)\,r(w,y),
  \label{eq:factor}
\end{equation}
and if $r(w,y)>0$, ranking the models by their agreement with the wearable gives the same order as ranking them by $r(s_i,y)$, which for a binary state increases with each model's AUC on $\mathrm{cal}(p)$.
\end{proposition}

\Cref{eq:partial} is the standard partial-correlation identity, and \cref{eq:factor} is the single-factor structure that unsupervised ensemble methods rely on \cite{parisi2014ranking}; the supplementary gives the proof and the link to AUC. The identity holds for any variables, so it applies to these ranks.

The result has two direct consequences and suggests a third, all tested in \cref{sec:why}; the supplementary bounds how far the order can change when the residual correlations are small but nonzero. \emph{(i) A weaker wearable shrinks the weights without reordering them.} Under \cref{eq:factor}, $r(w,y)$ multiplies every $a_i(p)$ by the same factor, so a weaker wearable moves $\pi(p)$ toward uniform weighting without changing the order of the agreements; with a finite enrollment block, however, $a(p)$ is noisy, so the benefit shrinks as the wearable weakens. \emph{(ii) A depth reference shares the models' errors.} Take a reference score $d$ computed from depth, such as another depth model or the models' consensus. It observes the same body as the models, and $r(s_i,d\,|\,y)$ is positive in our data (\cref{fig:prop-test}b). The second term of \cref{eq:partial} then favors models that share $d$'s errors and can change their order; the models' consensus is the extreme case. Depth models therefore cannot reliably rank one another, because they lack the independent errors that unsupervised ensemble methods assume \cite{dawid1979maximum,parisi2014ranking}. \emph{(iii) Imitation asks for more than ranking does.} Distillation asks a depth model to reproduce all of $w$, including variation that the state does not explain and depth cannot see, whereas ranking the models needs only the shared factor $r(w,y)$.

Residual independence is an idealization. Wrist acceleration and depth motion both capture large body movements, which can favor models that track arm motion; \cref{eq:partial} quantifies this effect. Enrollment must also satisfy $\mathrm{Var}(y)>0$, so the block must span both states. Per-person normalization in stress sensing similarly uses data across conditions rather than from one condition alone \cite{plarre2011continuous,wijsman2011towards,ahmed2016rebreathe}.

\section{Experiments}
\label{sec:experiments}

\subsection{Evaluation Protocol}
\label{sec:protocol}

For stress, we use five participant-disjoint folds over all 71 participants. Craving is evaluated on the 22 participants with OUD. Participants with constant craving ratings have no positive--negative pairs from which to compute AUC, and participants with repeated sessions are used only for training, so that no person contributes more than once to the held-out evaluation. This leaves ten eligible participants, and we evaluate craving by leave-one-subject-out over them; the others are used only for training. Folds are fixed and shared by every encoder, sensor, and method, so every comparison uses the same participants. Within each training side, a separate participant-disjoint validation split sets early stopping and encoder choice; no selection step uses a held-out fold.

For each fused result, 24 windows per participant form the unlabeled enrollment block $\mathrm{cal}(p)$, and the remaining windows are scored (\cref{eq:route}); enrollment windows are never scored. Windows are 30\,s long with a 15\,s stride, as in prior stress-sensing work \cite{kim2024deep,hhiss2025,yang2025deep,awada2023new}, so a scored window can overlap an enrollment window. As a control, restricting evaluation to the \nKeptS{} of windows with no overlap preserves a stress gain of \nGapGainS{} \nGapGainCIS{} over uniform fusion (\cref{tab:deploy}). The protocol needs more than 30 windows, enough for both enrollment and scoring, which 70 of 71 stress participants and all ten held-out craving participants have. Each reported value averages 200 random enrollment draws and three seeds; \cref{sec:deploy} replaces the random draws with a realistic onboarding block. All methods use the same centered features, scored windows, and draws. We compute metrics per participant, average within each fold, and report the mean and standard deviation across folds. We use AUC because it does not depend on a threshold; 95\% intervals come from a participant cluster bootstrap ($B{=}2000$, resampling folds and then participants).

\subsection{Depth and Wrist Models}
\label{sec:models}

We compare ten frozen depth encoders in three families: general visual (SigLIP~2
\cite{tschannen2025siglip2}, DINOv2 \cite{oquab2024dinov2}, DINOv3 \cite{simeoni2025dinov3},
PE-Core \cite{bolya2025perception}, two ResNets \cite{he2016resnet}), human-centric (ViTPose
\cite{xu2022vitpose}, Sapiens \cite{khirodkar2024sapiens}) and multimodal (ImageBind
\cite{girdhar2023imagebind}, Omnivore \cite{girdhar2022omnivore}). Each is read out in
eight ways (two streams and four temporal heads). We pick one encoder per family with nested
leave-one-fold-out validation. For the wrist, we compare supervised, masked-reconstruction and
frozen foundation encoders. \Cref{tab:models} lists the selected models.

\begin{table}[]
  \centering
  \footnotesize
  \setlength{\tabcolsep}{3pt}
  \resizebox{\linewidth}{!}{%
  \begin{tabular}{llcllc}
    \toprule
     & \multicolumn{2}{c}{\textbf{Stress}} & & \multicolumn{2}{c}{\textbf{Craving}} \\
    \cmidrule(lr){2-3}\cmidrule(lr){5-6}
    \textbf{Family} & Encoder & AUC & & Encoder & AUC \\
    \midrule
    \multicolumn{6}{l}{\emph{Depth models (deployed)}}\\
    vision     & ResNet-50 & \pmsd{0.629}{0.043} & & ResNet-18 & \pmsd{0.658}{0.320} \\
    pose       & ViTPose   & \pmsd{0.665}{0.070} & & ViTPose   & \pmsd{0.788}{0.122} \\
    multimodal & Omnivore  & \pmsd{0.614}{0.074} & & Omnivore  & \pmsd{0.734}{0.187} \\
    \midrule
    \multicolumn{6}{l}{\emph{Wrist models (enrollment only)}}\\
    supervised & LSTM       & \pmsd{0.896}{0.019} & & Transformer & \pmsd{0.718}{0.157} \\
    masked     & LIMU-BERT  & \pmsd{0.892}{0.025} & & LIMU-BERT   & \pmsd{0.696}{0.187} \\
    foundation & PRIMUS     & \pmsd{0.853}{0.040} & & NormWear    & \pmsd{0.756}{0.211} \\
    \bottomrule
  \end{tabular}}
  \caption{\textbf{Depth \& wrist models.} One frozen encoder per family, selected on validation
  (nested for depth). Held-out AUC of each model alone, mean $\pm$ s.d.\ across folds of per-participant AUC, averaged over three seeds. Selection details in supplementary.}
  \label{tab:models}
\end{table}

\Cref{tab:models} shows two facts that matter for the rest of this section. For stress, the
wrist models are much stronger than any depth model (\nTeachLoS{} to \nTeachHiS{}, against at
most \nBestViewS{}). Distillation should help most here. For craving, the wrist models
(\nTeachLoC{} to \nTeachHiC{}) are no stronger than the fused depth models (\nWC{}).

\subsection{Teacher or Judge}
\label{sec:main}

\Cref{tab:comparison} compares \textsc{Warrant} with three groups of methods. The first is six
published privileged distillation methods \cite{hinton2015distilling,ullah2025improving,peng2026datw,
chen2026comodo,aslam2024mtpkdot,xiao2023thermastrain}. They use the three wrist models as
teachers during training, with the same three depth models, folds and frozen encoders. The second
is seven ensemble rules that get the same depth models and no wearable: fixed rules
\cite{kittler1998combining,ho1994decision,cormack2009rrf,wolpert1992stacked} and dynamic selection
\cite{woods1997ola,ko2008knora,cruz2015metades}. The third is two unsupervised ensemble methods
that, like ours, set weights per person, but from that person's depth scores alone
\cite{ahsen2019unsupervised,dawid1979maximum}.

\begin{table*}[t]
  \centering
  \footnotesize
  \setlength{\tabcolsep}{4pt}
  \renewcommand{\arraystretch}{0.92}
  \begin{tabular}{lcccc}
    \toprule
     & \multicolumn{2}{c}{\textbf{Stress}} & \multicolumn{2}{c}{\textbf{Craving}} \\
    \cmidrule(lr){2-3}\cmidrule(lr){4-5}
    \textbf{Method} & AUC & \textsc{Warrant} minus it [95\% CI] & AUC & \textsc{Warrant} minus it [95\% CI] \\
    \midrule
    \multicolumn{5}{l}{\emph{Privileged distillation: the wearable is a teacher at training time}}\\
    mean-KD~\cite{hinton2015distilling} & \pmsd{0.631}{0.058} & $+0.118$ {\scriptsize $[+0.025,+0.218]$\,*} & \pmsd{0.687}{0.247} & $+0.160$ {\scriptsize $[+0.058,+0.279]$\,*} \\
    MTKD-AR~\cite{ullah2025improving} & \pmsd{0.631}{0.057} & $+0.118$ {\scriptsize $[+0.026,+0.216]$\,*} & \pmsd{0.686}{0.245} & $+0.162$ {\scriptsize $[+0.059,+0.280]$\,*} \\
    DATW~\cite{peng2026datw} & \pmsd{0.619}{0.055} & $+0.130$ {\scriptsize $[+0.035,+0.231]$\,*} & \pmsd{0.695}{0.238} & $+0.152$ {\scriptsize $[+0.055,+0.267]$\,*} \\
    COMODO~\cite{chen2026comodo} & \pmsd{0.627}{0.051} & $+0.123$ {\scriptsize $[+0.026,+0.224]$\,*} & \pmsd{0.677}{0.260} & $+0.170$ {\scriptsize $[+0.062,+0.287]$\,*} \\
    MT-PKDOT~\cite{aslam2024mtpkdot} & \pmsd{0.632}{0.055} & $+0.117$ {\scriptsize $[+0.029,+0.207]$\,*} & \pmsd{0.745}{0.228} & $+0.102$ {\scriptsize $[+0.010,+0.205]$\,*} \\
    ThermaStrain~\cite{xiao2023thermastrain} & \pmsd{0.622}{0.062} & $+0.127$ {\scriptsize $[+0.028,+0.231]$\,*} & \pmsd{0.710}{0.269} & $+0.137$ {\scriptsize $[+0.033,+0.254]$\,*} \\
    \emph{Same student, no teacher (control)} & \pmsd{0.647}{0.055} & $+0.102$ {\scriptsize $[+0.019,+0.187]$\,*} & \pmsd{0.725}{0.255} & $+0.122$ {\scriptsize $[+0.025,+0.226]$\,*} \\
    \midrule
    \multicolumn{5}{l}{\emph{Ensembles of the same depth models, no wearable: fixed rules and dynamic selection}}\\
    Mean probability~\cite{kittler1998combining} & \pmsd{0.665}{0.073} & $+0.084$ {\scriptsize $[+0.042,+0.129]$\,*} & \pmsd{0.819}{0.170} & $+0.028$ {\scriptsize $[-0.040,+0.092]$} \\
    Rank average~\cite{ho1994decision} & \pmsd{0.677}{0.085} & $+0.072$ {\scriptsize $[+0.041,+0.103]$\,*} & \pmsd{0.791}{0.180} & $+0.056$ {\scriptsize $[-0.004,+0.120]$} \\
    RRF~\cite{cormack2009rrf} & \pmsd{0.667}{0.091} & $+0.082$ {\scriptsize $[+0.044,+0.126]$\,*} & \pmsd{0.794}{0.180} & $+0.053$ {\scriptsize $[-0.006,+0.119]$} \\
    Stacking~\cite{wolpert1992stacked} & \pmsd{0.638}{0.062} & $+0.111$ {\scriptsize $[+0.063,+0.169]$\,*} & \pmsd{0.690}{0.212} & $+0.157$ {\scriptsize $[+0.069,+0.249]$\,*} \\
    OLA~\cite{woods1997ola} & \pmsd{0.645}{0.057} & $+0.104$ {\scriptsize $[+0.055,+0.159]$\,*} & \pmsd{0.763}{0.163} & $+0.084$ {\scriptsize $[+0.048,+0.122]$\,*} \\
    KNORA-U~\cite{ko2008knora} & \pmsd{0.643}{0.051} & $+0.106$ {\scriptsize $[+0.058,+0.157]$\,*} & \pmsd{0.725}{0.179} & $+0.122$ {\scriptsize $[+0.067,+0.175]$\,*} \\
    META-DES~\cite{cruz2015metades} & \pmsd{0.615}{0.047} & $+0.134$ {\scriptsize $[+0.072,+0.189]$\,*} & \pmsd{0.684}{0.174} & $+0.164$ {\scriptsize $[+0.099,+0.229]$\,*} \\
    \midrule
    \multicolumn{5}{l}{\emph{Unsupervised per-person ensembles: weights from the person's depth scores alone}}\\
    SUMMA~\cite{ahsen2019unsupervised} & \pmsd{0.676}{0.084} & $+0.073$ {\scriptsize $[+0.046,+0.102]$\,*} & \pmsd{0.752}{0.199} & $+0.095$ {\scriptsize $[+0.047,+0.154]$\,*} \\
    Dawid--Skene~\cite{dawid1979maximum} & \pmsd{0.659}{0.073} & $+0.090$ {\scriptsize $[+0.058,+0.127]$\,*} & \pmsd{0.776}{0.193} & $+0.071$ {\scriptsize $[+0.009,+0.144]$\,*} \\
    \midrule
    \multicolumn{5}{l}{\emph{Ours: the wearable is a judge at enrollment}}\\
    Equal weights, no wearable (ablation) & \pmsd{0.677}{0.088} & $+0.072$ {\scriptsize $[+0.044,+0.100]$\,*} & \pmsd{0.790}{0.179} & $+0.057$ {\scriptsize $[-0.000,+0.121]$} \\
    \textbf{\textsc{Warrant}} & \textbf{\pmsd{\textbf{0.749}}{0.077}} & --- & \textbf{\pmsd{\textbf{0.847}}{0.132}} & --- \\
    \bottomrule
  \end{tabular}
  \caption{\textbf{Comparison with published methods.} Held-out AUC, and the paired difference to \textsc{Warrant} with a 95\% participant cluster bootstrap interval; an asterisk marks an interval that excludes zero. Every row uses the same three frozen depth models, wrist models, folds, participants, calibration draws and scored windows, and is a mean over three seeds of the depth models (trained rows use the matching training seed). Distillation uses the wrist models as teachers during training; the control trains the mean-KD student on labels alone. Rank average ranks each model's scores among the person's scored windows; the equal-weights ablation ranks them against the enrollment block (Eq.~\ref{eq:route}), which changes mean AUC by at most 0.002. Dynamic selection estimates competence from other participants' labels.}
  \label{tab:comparison}
\end{table*}

\paragraph{Distillation underperforms its own inputs.} Every distillation method underperforms its best frozen depth input: the best reaches \nBestImitS{} for stress and \nBestImitC{} for craving, versus \nBestViewS{} and \nBestViewC{} for the best depth model. \textsc{Warrant} is ahead by \nImitGapLoS{} to \nImitGapHiS{} for stress and \nImitGapLoC{} to \nImitGapHiC{} for craving, with intervals excluding zero for all six methods on both tasks. The student falls short with or without the teacher: without it, the student scores \nNoTeachS{} and \nNoTeachC{}, and the teacher changes these by only \nTeachEffS{} and \nTeachEffC{}, within noise. As a judge, the same wrist models let \textsc{Warrant} improve over uniform fusion of the same depth models by \nGainS{} \nGainCIS{} for stress and \nGainC{} \nGainCIC{} for craving, although the craving interval includes zero. The wearable thus helps as a judge, not as a teacher.

\paragraph{Wearable-guided weighting beats depth-only ensembles.} Without any wearable, the best ensemble reaches \nBestEnsS{} for stress and \nBestEnsC{} for craving, above every distillation method; \textsc{Warrant} reaches \nWS{} and \nWC{}. For stress, it is ahead of \nEnsSigS{} ensemble baselines with intervals excluding zero. For craving, it is ahead of all \nNEnsC{}, with \nEnsSigC{} intervals excluding zero and three fixed rules within noise, as \cref{prop:order}(i) predicts for a weaker wearable with less to add. Dynamic selection is the weakest group on both tasks, consistent with competence estimated from other people transferring poorly. The two unsupervised per-person methods do not beat uniform fusion, as \cref{prop:order}(ii) predicts when models share errors. Fitting per-person weights to the wearable instead needs a longer block to match \textsc{Warrant} and falls below uniform fusion on craving with short blocks (supplementary). The gain thus needs both the wearable and a weighting rule simple enough for a short enrollment block.

\begin{figure}[t]
  \centering
  \includegraphics[width=0.88\columnwidth]{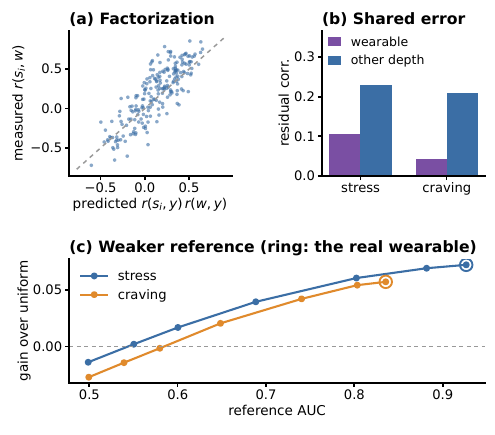}
  \caption{\textbf{\Cref{prop:order} against the data.} \textbf{(a)} One point per participant and
  depth model (stress). The measured agreement with the wearable follows the predicted product.
  \textbf{(b)} Residual correlation given the state, which \cref{prop:order} needs to be zero:
  about half as large for the wearable as between depth models. \textbf{(c)} Gain over uniform fusion as
  noise is added to the wearable. The ring marks the real wearable.}
  \label{fig:prop-test}
\end{figure}

\subsection{Why the Weights Work}
\label{sec:why}

We test the premise of \cref{prop:order} and two of its predictions: the best model is person-specific but stable, shared errors keep depth from identifying it, and the benefit shrinks gracefully as the wearable weakens.


\begin{table}[b]
  \centering
  \footnotesize
  \setlength{\tabcolsep}{4pt}
  \begin{tabular}{lcc}
    \toprule
    \textbf{Source of the weights} & $\rho$ within & picks best \\
    \midrule
    \textbf{Wearable $a(p)$ (\textsc{Warrant})} & \textbf{$+0.52$} & \textbf{55.3\%} \\
    Learned from depth statistics & $-0.17$ & 31.2\% \\
    Retrieved from similar participants & $-0.04$ & 30.1\% \\
    depth consensus & $+0.03$ & 29.1\% \\
    \midrule
    Chance & $0.00$ & 33.3\% \\
    \bottomrule
  \end{tabular}
  \caption{\textbf{Can depth supply the weights?} Each row computes $a(p)$ from a different source. $\rho$ within: rank correlation between $a(p)$ and the models' held-out AUCs for that person. Picks best: how often the top weight goes to the person's best model. Stress, 70 participants, three seeds.}
  \label{tab:substitutes}
\end{table}

\paragraph{The best model varies across people but is stable within a person.} Across draws and seeds, the three models are best for \nShareA{}, \nShareB{}, and \nShareC{} of participants, respectively, so no fixed weighting serves most people (\cref{fig:teaser}a). This preference is stable, not resampling noise: when each task block is split into non-overlapping halves, the same model wins on both for \nStabTAgreeS{} of participants, versus \nStabTNullS{} by chance ($p\nStabTPS{}$), and the person--model AUC pattern has split-half reliability \nStabTRelS{} \nStabTRelCIS{} (\nStabBRelS{} \nStabBRelCIS{} when whole blocks alternate). This stability makes one-time estimation possible. From 24 unlabeled windows, \textsc{Warrant} assigns its highest weight to the best model \nPickS{} of the time, versus \nPickFixed{} for the population-best model, and recovers \nOracleShareS{} of the gain of oracle weights fitted to the same windows' labels (\nOracleS{}; \nOracleShareC{} for craving). In contrast, another participant's weights score \nPermS{}, below uniform fusion (\nUnifS{}). The useful weights are thus person-specific but stable enough to estimate once at enrollment and apply to the person's remaining windows.

\paragraph{Depth predicts who benefits, but not which model to trust.} Three depth-only references, each fitted leave-one-participant-out without wearable data or labels, rank the models no better than chance, and the two published unsupervised methods also fail (\cref{tab:substitutes,tab:comparison}); the wearable reaches a within-participant $\rho$ of \nRhoWear{}. The reason is shared error, as \cref{prop:order}(ii) predicts: given the state, a model's residual correlates at \nResidDepthS{} with the other depth models but only \nResidWearS{} with the wearable (\cref{fig:prop-test}b), and $r(s_i,w)$ follows $r(s_i,y)\,r(w,y)$ across participants and models (correlation \nFactorCorrS{}; \cref{fig:prop-test}a). Model disagreement still predicts each participant's gain ($\rho=\nRhoDisagree{}$; supplementary). Depth can thus tell when weighting will help, but not how to weight.

\paragraph{A weaker wearable still helps, to a limit.} Adding independent noise to the wearable score tests \cref{prop:order}(i): the gain falls smoothly and reaches zero near a reference AUC of \nBreakEvenS{} for stress and \nBreakEvenC{} for craving (\cref{fig:prop-test}c). With 24 windows, a reference with no signal gives random rather than uniform weights and costs \nNoiseCostS{}. The fused wearable reference $w$ is above this limit (\nWearRefS{} and \nWearRefC{} AUC on the scored windows), so the wearable need not beat depth; it needs only enough independent signal to rank the models.

\subsection{Toward Deployment}
\label{sec:deploy}

\begin{table}[h!]
  \centering
  \footnotesize
  \setlength{\tabcolsep}{3pt}
  \resizebox{\linewidth}{!}{%
  \begin{tabular}{lcccccc}
    \toprule
     & \multicolumn{3}{c}{\textbf{Stress}} & \multicolumn{3}{c}{\textbf{Craving}} \\
    \cmidrule(lr){2-4}\cmidrule(lr){5-7}
    \textbf{Calibration and scoring unit} & ours & unif. & gain & ours & unif. & gain \\
    \midrule
    24 random windows, per window & 0.749 & 0.677 & $+0.072$$^{*}$ & 0.847 & 0.790 & $+0.057$ \\
    \quad no overlap with calibration & 0.736 & 0.680 & $+0.056$$^{*}$ & 0.836 & 0.795 & $+0.041$ \\
    \quad per task block & 0.803 & 0.720 & $+0.083$$^{*}$ & 0.878 & 0.821 & $+0.057$ \\
    Onboarding block, per window & 0.704 & 0.662 & $+0.042$ & 0.808 & 0.767 & $+0.040$ \\
    \quad per task block & 0.790 & 0.731 & $+0.059$ & 0.794 & 0.774 & $+0.020$ \\
    \bottomrule
  \end{tabular}}
    \caption{\textbf{Enrollment and scoring protocols.} \textsc{Warrant} versus uniform fusion of the same models. \emph{No overlap}: only windows sharing no time with enrollment are scored. \emph{Per task block}: one score per block, the mean of its windows. \emph{Onboarding}: enroll on the first four windows of the first rest and negative-recall blocks, then remove both and score all other blocks. An asterisk marks a 95\% interval excluding zero.}
  \label{tab:deploy}
\end{table}

The main protocol draws 24 enrollment windows at random, but eight already give a stress gain of \nSizeEightS{}, rising to \nSizeMaxS{} with 32 (supplementary). Beyond the overlap control of \cref{sec:protocol}, \cref{tab:deploy} tests two changes a deployment would make. \emph{Brief onboarding.} A clinic would record one short block, not random windows. We enroll on the first four windows of the first rest block and of one spoken stress block, about two minutes in total, and remove both blocks before scoring. With only eight windows, about half of the stress gain remains (\nOnbGainS{} \nOnbGainCIS{} with negative recall, \nOnbArithGainS{} \nOnbArithGainCIS{} with serial subtraction), so the gain does not depend on randomly drawn enrollment windows, provided the block spans both states, as \cref{prop:order} requires. \emph{Block-level decisions.} Window-level alerts risk the alarm fatigue documented for hospital monitors \cite{paine2015alarm}, so we also score each task block, the unit a clinician would review. \textsc{Warrant} then reaches \nBlockS{} for stress and \nBlockC{} for craving, while stress distillation stays between \nBlockDistLoS{} and \nBlockDistHiS{} (supplementary): the stress advantage grows at the unit a clinician would use, while craving gains keep the same sign but stay within noise with ten participants.

\paragraph{Label checks: stress beyond task identity.} On counting aloud versus serial subtraction, two speaking tasks, \textsc{Warrant} reaches \nMatchedW{}, above uniform fusion by \nMatchedGain{} \nMatchedGainCI{}. Independently, wrist electrodermal activity, which no model uses, shows more skin-conductance responses in the active stress tasks (negative recall, serial subtraction, Stroop) than in rest. Both checks suggest the label captures stress-related changes beyond the task performed (supplementary).

\section{Conclusion}
\label{sec:conclusion}
We asked how a wearable sensor available during enrollment, but not at deployment, should help contactless depth stress and craving sensing. Distillation does not: six published methods score below the best frozen depth model they were given, and the same student does as well without the teacher. \textsc{Warrant} instead uses the wearable as a judge, setting person-specific weights over frozen depth models from one unlabeled block in closed form. It outperforms every distillation method on both tasks and every ensemble baseline for stress. \Cref{prop:order} explains why a wearable no stronger than depth can still rank the models, while depth cannot rank itself. We release the corpus and the encoder benchmark.


\paragraph{Limitations.} Craving is rated only by the 22 participants with OUD and evaluated leave-one-subject-out, so its estimates are noisy; for most of these participants, craving also follows the stress cue used to elicit it. Enrollment must span both states, and the cross-sensor error independence in \cref{prop:order} holds only approximately (\cref{sec:why}). Finally, results come from one laboratory corpus; ward and home deployment, and other tasks meeting the conditions in \cref{sec:method}, remain future work.


\paragraph{Responsible use.} \textsc{Warrant} is intended for consensual care; all participants gave informed consent. People in recovery value anonymity \cite{rubya2017anonymity} and want their providers involved \cite{hampton2025digital,lyzwinski2024acceptability}, so the output is a per-block summary for a clinician to review with the person, not an automatic or punitive decision.


\section*{LLM Usage Statement}
We used generative AI tools (Claude, Anthropic) for language editing throughout the paper, \LaTeX{} debugging, assistive coding of the evaluation and analysis scripts, and consistency checks against experimental outputs. All AI-assisted work was reviewed and verified by the authors, who take full responsibility for the final content.

{
    \small
    \bibliographystyle{ieeenat_fullname}
    \bibliography{main_refs,new_refs}
}

\clearpage
\appendix                           
\maketitlesupplementary             

\setcounter{figure}{0}   \renewcommand{\thefigure}{S\arabic{figure}}
\setcounter{table}{0}    \renewcommand{\thetable}{S\arabic{table}}
\setcounter{equation}{0} \renewcommand{\theequation}{S\arabic{equation}}

\section{Proof of Proposition 1}
\label{sec:supp-proof}

Fix a participant and treat the enrollment windows as the sample. Let $y$ be the state, $s_i$ a
depth model's score and $w$ the wearable score, with $\mathrm{Var}(y)>0$.

\paragraph{Step 1: split each score into a state part and a remainder.}
Regress each score on $y$ by least squares:
\begin{equation}
  \begin{aligned}
  s_i&=\alpha_i y+e_i, &\alpha_i&=\mathrm{Cov}(s_i,y)/\mathrm{Var}(y),\\
  w&=\beta y+u, &\beta&=\mathrm{Cov}(w,y)/\mathrm{Var}(y).
  \end{aligned}
\end{equation}
This split always exists and assumes nothing. By construction, the remainders are uncorrelated
with the state: $\mathrm{Cov}(e_i,y)=\mathrm{Cov}(u,y)=0$.

\paragraph{Step 2: the covariance of the two scores.}
Expanding the product and dropping the two terms that Step~1 makes zero,
\begin{equation}
  \mathrm{Cov}(s_i,w)=\alpha_i\beta\,\mathrm{Var}(y)+\mathrm{Cov}(e_i,u).
\end{equation}

\paragraph{Step 3: divide by the two standard deviations.}
From Step~1, $r(s_i,y)=\alpha_i\sigma_y/\sigma_{s_i}$ and $r(w,y)=\beta\sigma_y/\sigma_w$, so the
first term becomes $r(s_i,y)\,r(w,y)$. For the second, the variance of a least-squares remainder
is $\sigma_{e_i}^2=\sigma_{s_i}^2\big(1-r(s_i,y)^2\big)$, and likewise for $u$. The partial
correlation is defined as $r(s_i,w\,|\,y)=\mathrm{Cov}(e_i,u)/(\sigma_{e_i}\sigma_u)$.
Substituting gives the identity stated in Proposition~1 of the main paper:
\begin{equation}
  \begin{aligned}
  r(s_i,w)={}&r(s_i,y)\,r(w,y)\\
  &+r(s_i,w\,|\,y)\sqrt{\big(1-r(s_i,y)^2\big)\big(1-r(w,y)^2\big)}.
  \end{aligned}
  \label{eq:supp-partial}
\end{equation}

\paragraph{Step 4: the special case.}
If the two remainders are uncorrelated, $\mathrm{Cov}(e_i,u)=0$ and the second term of
\cref{eq:supp-partial} vanishes. This leaves $r(s_i,w)=r(s_i,y)\,r(w,y)$, the product form in the
main paper. The factor $r(w,y)$ does not depend on $i$. If it is positive, multiplying every
$r(s_i,y)$ by it keeps their order. \qed

\paragraph{Remarks.} The identity holds for any real-valued variables, so it holds for ranks, where Pearson's correlation of the ranks is Spearman's $\rho$. It is algebraic: it holds exactly for the sample correlations on the enrollment windows. What holds only approximately is the condition $\mathrm{Cov}(e_i,u)=0$. Even when the population residual correlation is zero, its sample value on $n$ windows is of order $1/\sqrt{n}$ (about $0.2$ for $n=24$), and this, not the identity, is what can reorder the models.

\paragraph{Corollary (approximate independence).} Suppose $|r(s_i,w\,|\,y)|\le\varepsilon$ for every model $i$, and $r(w,y)>0$. Since the square root in \cref{eq:supp-partial} is at most one,
\begin{equation*}
\Big|\tfrac{r(s_i,w)}{r(w,y)} - r(s_i,y)\Big| \;\le\; \tfrac{\varepsilon}{r(w,y)}.
\end{equation*}
Hence, any two models with $r(s_i,y)-r(s_j,y)>2\varepsilon/r(w,y)$ are ranked correctly by their agreement with the wearable. A weaker wearable (smaller $r(w,y)$) widens this margin, so it can separate only models whose quality differs more.

\paragraph{From correlation to AUC.} For a binary state with positive rate $p$ on $n$ windows and no ties, the correlation between a model's ranks and $y$ is $r(s_i,y)=(2\,\mathrm{AUC}_i-1)\sqrt{3p(1-p)}\,n/\sqrt{n^2-1}$, an increasing function of that model's AUC on the same windows. Ordering models by $r(s_i,y)$ is therefore ordering them by AUC on $\mathrm{cal}(p)$; that this order carries over to the scored windows is the within-person stability shown in Sec.~6.4.

\paragraph{How well each reference orders the models.} \Cref{tab:corollary} reports, on the enrollment blocks of the main results (200 draws per participant, three seeds, every score ranked within its block), how often a reference orders a pair of depth models the way their agreement with the state does. The wearable's accuracy rises steadily with the pair's quality gap, from \nCorLowWearS{} for near-ties to \nCorTopWearS{} for pairs that differ by 0.5 or more (craving \nCorLowWearC{} to \nCorTopWearC{}), so its errors fall where a wrong choice costs little. The consensus of the other two depth models stays near chance at every gap (\nCorTopConsS{} and \nCorTopConsC{} at the largest).

Subtracting \cref{eq:supp-partial} for two models $i$ and $j$ shows why. With $\rho_i=r(s_i,w\,|\,y)$ and $q_i=\sqrt{1-r(s_i,y)^2}$,
\begin{equation}
  \begin{aligned}
  a_i-a_j={}&r(w,y)\,\big[r(s_i,y)-r(s_j,y)\big]\\
  &+\sqrt{1-r(w,y)^2}\,\big[\rho_i q_i-\rho_j q_j\big].
  \end{aligned}
  \label{eq:supp-pair}
\end{equation}

The first term is the quality gap scaled by the reference's signal. The second is the difference between the two models' residual terms, and the pair is misordered only when it is larger than the first and of opposite sign. A good reference therefore needs signal and residual correlations that differ little between models. The bottom rows of \cref{tab:corollary} give both quantities. On stress, the consensus carries much less signal than the wearable (\nCorSignalConsS{} against \nCorSignalWearS{}). On craving the two carry similar signal, but the consensus shares far more error with the depth models (\nCorSharedConsC{} against \nCorSharedWearC{}).

\paragraph{Why near-ties stay near chance.} Two sources feed the second term of \cref{eq:supp-pair}. The first is sampling: even when the residuals are independent, a correlation over 24 windows has a standard deviation of about 0.2, so a pair whose scaled gap $r(w,y)\,|r(s_i,y)-r(s_j,y)|$ is small against this is ordered almost at random by any reference. The second is the error that the wearable shares with depth. We measure it by the spread of the wearable's residual correlation across the three models, the standard deviation of $\rho_1,\rho_2,\rho_3$ within a block. Shuffling $w$ within each class removes any shared residual and leaves sampling alone; the spread is then \nCorSpreadNullS{} on stress, against \nCorSpreadS{} for the real wearable (craving \nCorSpreadNullC{} and \nCorSpreadC{}). The excess is the shared error measured in the main paper (Fig.~4b). A longer enrollment block reduces only the first source, consistent with the gain growing with enrollment size (\cref{sec:supp-tests-design}).

\paragraph{The worst-case guarantee.} The Corollary replaces the second term of \cref{eq:supp-pair} with its largest possible value, every residual correlation at $\varepsilon$ with opposite signs for the two models. It is a deterministic floor, not a description of typical blocks. On 24 windows, the largest of three residual correlations is large by sampling alone, so the median margin $2\varepsilon/r(w,y)$ is \nCorMarginS{} for stress (craving \nCorMarginC{}), wider than most quality gaps, and the Corollary certifies \nCorCovS{} of pairs (craving \nCorCovC{}). Using the pair's own residual correlations instead, $m_{ij}=\big(|\rho_i|q_i+|\rho_j|q_j\big)\sqrt{1-r(w,y)^2}\,/\,r(w,y)$, certifies \nCorCovTightS{} (craving \nCorCovTightC{}). The remaining correct orderings in \cref{tab:corollary} are typical, not guaranteed. As an implementation check, \cref{eq:supp-partial} holds to $10^{-15}$ on every block, and no pair certified by either margin is misordered.

\begin{table}[t]
  \centering
  \footnotesize
  \setlength{\tabcolsep}{4pt}
  \begin{tabular}{lcccc}
    \toprule
     & \multicolumn{2}{c}{\textbf{Stress}} & \multicolumn{2}{c}{\textbf{Craving}} \\
    \cmidrule(lr){2-3}\cmidrule(lr){4-5}
    Quality gap & wearable & consensus & wearable & consensus \\
    \midrule
    0--0.1 & 54\% & 49\% & 58\% & 47\% \\
    0.1--0.2 & 63\% & 50\% & 60\% & 53\% \\
    0.2--0.3 & 70\% & 50\% & 66\% & 49\% \\
    0.3--0.5 & 80\% & 50\% & 70\% & 51\% \\
    $\ge$0.5 & 91\% & 56\% & 81\% & 57\% \\
    \midrule
    Signal $r(\cdot,y)$ & 0.59 & 0.22 & 0.49 & 0.40 \\
    Shared error & $+0.10$ & $+0.22$ & $+0.04$ & $+0.20$ \\
    \bottomrule
  \end{tabular}
  \caption{\textbf{Which reference orders the depth models.} On each enrollment block, the share of model pairs that a reference orders as their agreement with the state does, by the pair's quality gap $|r(s_i,y)-r(s_j,y)|$. The reference is the wearable (\textsc{Warrant}) or the consensus of the other two depth models, the depth-only source of Fig.~1b in the main paper. Bottom: the two quantities of Proposition~1 for each reference, its signal $r(\cdot,y)$ and its shared error, the mean residual correlation with the depth models. Per participant over 200 draws and three seeds, then within fold and across folds.}
  \label{tab:corollary}
\end{table}

\section{Testing the Weights}
\label{sec:supp-tests}

\textsc{Warrant} claims that the wearable sets weights that fit each person. This section tests
that claim in four steps: whether there is a per-person choice to make
(\cref{sec:supp-tests-choice}), whether the wearable makes it for the reason Proposition~1 gives
(\cref{sec:supp-tests-why}), whether anything else makes it as well (\cref{sec:supp-tests-alt}),
and whether the result depends on design choices (\cref{sec:supp-tests-design}). Every test uses
the frozen depth models' own held-out scores and the wrist models' own out-of-fold scores, and
follows the main protocol: 24 enrollment windows per participant, scores computed on the
remaining windows, means over 200 enrollment draws and over three seeds of the depth models.
Stress uses the 70 participants with enough windows, and craving the ten held-out participants
with OUD.

\begin{figure}[t]
  \centering
  \includegraphics[width=\linewidth]{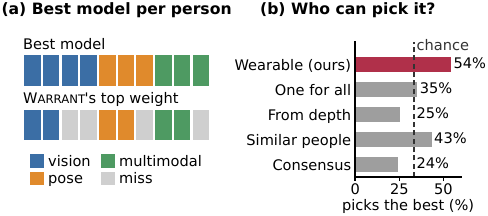}
  \caption{\textbf{The per-person choice for craving (main paper, Fig.~1).} Ten held-out participants with OUD.
  \textbf{(a)} One column per participant (depth models of seed 42); gray marks where \textsc{Warrant}'s top
  weight misses the person's best model. \textbf{(b)} How often each source of weights picks the
  person's best model, over every enrollment draw and three seeds.}
  \label{fig:prior-craving}
\end{figure}

\begin{figure}[t]
  \centering
  \includegraphics[width=\linewidth]{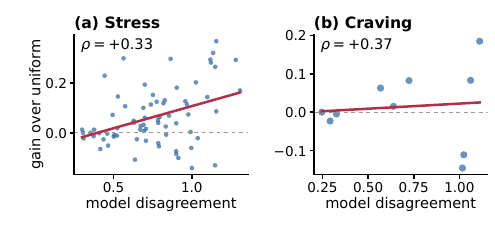}
  \caption{\textbf{Model disagreement predicts the size of the gain.} One point per participant,
  depth models of seed 42: disagreement between the three depth models (one minus their mean pairwise rank
  correlation) against the participant's gain of \textsc{Warrant} over uniform fusion.
  \textbf{(a)} Stress, 70 participants. \textbf{(b)} Craving, ten participants. Disagreement
  predicts how much the weighting helps, not which model to pick.}
  \label{fig:disagreement}
\end{figure}

\subsection{Is there a per-person choice?}
\label{sec:supp-tests-choice}

\paragraph{How stability is measured.} We split each participant's windows into two halves. Within every task block, the first half of its windows goes to one half and the second half to the other, with the window at the boundary dropped so that no two windows from different halves overlap in time. On each half we compute every depth model's AUC, averaged over the three seeds, and ask whether the same model is best in both. Chance is the agreement left when the second halves' best models are shuffled across participants, which keeps how often each model is best; $p$ counts how often 10{,}000 such shuffles reach the observed agreement. Reliability is the correlation between the two halves' AUC patterns, after removing each participant's mean over the three models, corrected to the full length with the Spearman--Brown formula~\cite{spearman1910correlation,brown1910some}; its interval resamples participants 2{,}000 times. In the stricter variant, whole task blocks alternate between the halves, separately among rest and among stress blocks, so the two halves share no block.

Weights can help only if the best depth model differs between people and stays the same within a person. The main paper shows this for stress (Fig.~1). \Cref{fig:prior-craving} repeats it for craving. The three models are best for \nShareAC{}, \nShareBC{} and \nShareCC{} of participants,
averaged over draws and seeds, and the same model is best in two halves of a person's data for
\nStabTAgreeC{} of participants against \nStabTNullC{} by chance, with reliability \nStabTRelC{}
\nStabTRelCIC{}. \textsc{Warrant} gives its top weight to the best model \nPickC{} of the time,
against 33.3\% by chance; in the figure, its top weight misses for \nFigMissC{} of the ten. Where
the models disagree more, the weighting helps more (\cref{fig:disagreement}b; $\rho=\nFigRhoC{}$
in this seed, \nRhoDisagreeRangeC{} across seeds). For stress, $\rho=\nFigRho{}$ in the plotted seed (\cref{fig:disagreement}a) and \nRhoDisagree{} over the three seeds, the value quoted in the main paper. With ten participants, the craving values are noisy:
they agree with stress, but they are not separate evidence.

\subsection{Does the wearable work for the reason Proposition~1 gives?}
\label{sec:supp-tests-why}
Proposition~1 predicts that agreement with the wearable orders the models by quality, provided the
wearable's errors are independent of theirs. We test the prediction and its condition.

\paragraph{The factorization.} For each participant and each depth model, we compute
$r(s_i,w)$, $r(s_i,y)$ and $r(w,y)$ on ranks over the participant's recording. Across participants
and models, $r(s_i,w)$ and the product $r(s_i,y)\,r(w,y)$ correlate at \nFactorCorrS{} for stress
and \nFactorCorrC{} for craving (Fig.~4a of the main paper), so the prediction holds.

\paragraph{The condition.} The residual correlation $r(s_i,w\,|\,y)$, which Proposition~1 assumes
to be zero, averages \nResidWearS{} for stress and \nResidWearC{} for craving. For a depth-only
reference, the mean rank of the other two models, it is \nResidDepthS{} and \nResidDepthC{}
(Fig.~4b of the main paper). The wearable is not exactly independent of the depth models; the
small positive value is consistent with both sensors recording large arm movements. It is,
however, much closer to independence than any depth reference. The proof section measures the same
quantities on the enrollment blocks themselves (\cref{tab:corollary}).

\subsection{Can anything else set the weights?}
\label{sec:supp-tests-alt}
If true labels, another person's weights, a single model, or one weighting for everyone did as well, the wearable would not be needed. We test each.

\paragraph{Depth-only references (Table~4 of the main paper).} Each reference replaces the wearable's agreements $a_i(p)$ with values computed from depth alone. They read the participant's whole unlabelled recording, more data than the 24 enrollment windows the wearable gets, and are fitted leave-one-participant-out, with no wearable data and no label from the test participant. Each participant is described by the same statistics: for every depth model, the mean, standard deviation and skewness of its scores and their mean distance from 0.5, plus the rank correlation between every
pair of models. \emph{Learned from depth statistics} fits a ridge regression, with its penalty chosen by cross-validation, that predicts each model's agreement with the wearable from these statistics and the model's identity, on all other participants. \emph{Retrieved from similar participants} averages the wearable agreements of the five participants whose statistics are most similar in cosine distance. \emph{Depth consensus} uses each model's rank correlation with the mean rank of the other two (as in \cref{tab:corollary}). Each reference is compared with the true per-model AUC on the scored windows of every draw.

\paragraph{True labels (upper bound for this rule).} We replace the wearable score in $a(p)$ with the true labels
of the same 24 enrollment windows and keep everything else fixed. This uses the test
participant's labels, so it bounds what any reference could do under this weighting rule and is not a method. It reaches \nOracleS{} for stress and \nOracleC{} for craving, and the wearable recovers \nOracleShareS{} and \nOracleShareC{} of its gain over uniform fusion. With labels, the top weight goes to the best model \nOraclePickS{} of the time for stress, against \nPickS{} with the wearable. Even labels do
not pick perfectly, because 24 windows give a noisy estimate.

\paragraph{Permutation control.}
We give each participant the weights $\pi$ of another participant, chosen at random, and score as
before. This scores \nPermS{} for stress and \nPermC{} for craving, below uniform fusion
(\nUnifS{} and \nUnifC{}). Non-uniform weights help only when they belong to the person.

\paragraph{Soft weights or one model.}
Putting all weight on the model with the highest agreement scores \nHardS{} for stress and \nHardC{} for craving; the soft weights score \nHardDiffS{} and \nHardDiffC{} higher. The softmax
hedges against a wrong pick, which happens about half the time.

\paragraph{Learned fixed weights.}
Stacked generalization~\cite{wolpert1992stacked} learns one set of weights on labeled data and
applies it to everyone. We fit a logistic regression to the depth scores of the validation
participants. It scores \nStackS{} for stress and \nStackC{} for craving, below uniform fusion
(\nUnifS{} and \nUnifC{}), and \textsc{Warrant} leads by \nStackDiffS{} \nStackCIS{} and
\nStackDiffC{} \nStackCIC{}. One weighting cannot fit everyone when the best model changes from
person to person (Fig.~1a of the main paper). No method, this one included, sees a test label,
and every method reads features centered on the test person's own unlabeled windows
(\cref{sec:supp-cohort}). \textsc{Warrant} differs only in comparing the depth scores with the
wearable's at enrollment.

\begin{figure}[t]
  \centering
  \includegraphics[width=\linewidth]{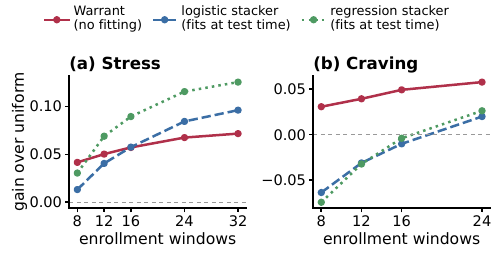}
  \caption{\textbf{Fitting per person needs a long enrollment.} Gain over uniform fusion by
  enrollment size. Stress uses the \nStkNS{} participants with enough windows for 32, craving all
  \nStkNC{}.}
  \label{fig:stacker-size}
\end{figure}

\paragraph{Fitting weights per person.} A stacker could instead fit weights to each new person, with the wearable as the target on the enrollment block. This fits a model per person, which our setting excludes, so we report it as a reference. We test a logistic regression on wearable pseudo-labels (above the median) and a least-squares fit of the wearable score (\cref{fig:stacker-size}). On craving, both fall below uniform fusion until 24 windows, and with 8 windows \textsc{Warrant} leads by \nStkGapLoC{} to \nStkGapHiC{}, both significant. On stress, they pass \textsc{Warrant} once the block has 12 to 16 windows, by at most \nStkMaxBehindS{}, never significantly.

\subsection{Do the design choices matter?}
\label{sec:supp-tests-design}

\paragraph{Reference-noise sweep.} Proposition~1 says a weaker wearable shrinks every $a_i$ by the same factor. To test this, we standardize the wearable score within each participant and add independent Gaussian noise of increasing standard deviation (\cref{tab:noise}; Figure~4c of the main paper). The gain falls smoothly as the reference weakens. It reaches zero when the reference's AUC is about \nBreakEvenS{} for stress and \nBreakEvenC{} for craving. Below that, the weighting is worse than uniform fusion, by \nNoiseCostS{} for stress and \nNoiseCostC{} for craving when the reference is pure noise. The reason is the size of the block. A rank correlation over 24 windows has a standard error near 0.2, so three uninformative correlations still differ, and the softmax turns those differences into weights. The identity in Proposition~1 holds exactly on each block, but its independence condition holds only in expectation, and this is the finite-sample cost it does not cover. The real wearable reference lies well above the break-even point on both tasks.

\begin{table}[t]
  \centering
  \footnotesize
  \setlength{\tabcolsep}{3pt}
  \resizebox{\linewidth}{!}{%
  \begin{tabular}{lcccccc}
    \toprule
     & \multicolumn{3}{c}{\textbf{Stress}} & \multicolumn{3}{c}{\textbf{Craving}} \\
    \cmidrule(lr){2-4}\cmidrule(lr){5-7}
    \textbf{Noise s.d.} & ref.\ AUC & picks best & gain & ref.\ AUC & picks best & gain \\
    \midrule
    none & 0.927 & 55.3\% & $+0.072$ & 0.836 & 54.2\% & $+0.057$ \\
    0.5 & 0.882 & 54.6\% & $+0.069$ & 0.803 & 53.4\% & $+0.054$ \\
    1 & 0.802 & 52.0\% & $+0.061$ & 0.740 & 50.6\% & $+0.042$ \\
    2 & 0.688 & 46.6\% & $+0.040$ & 0.648 & 44.8\% & $+0.020$ \\
    4 & 0.600 & 40.9\% & $+0.017$ & 0.580 & 39.1\% & $-0.002$ \\
    8 & 0.550 & 37.5\% & $+0.002$ & 0.539 & 35.4\% & $-0.014$ \\
    pure noise & 0.499 & 33.8\% & $-0.014$ & 0.499 & 32.5\% & $-0.027$ \\
    \bottomrule
  \end{tabular}}
  \caption{\textbf{Reference-noise sweep.} Independent Gaussian noise is added to the standardised wearable reference. Ref.\ AUC is the noisy reference's own AUC on the scored windows; gain is \textsc{Warrant} minus uniform fusion. The first row is the real wearable.}
  \label{tab:noise}
\end{table}

\paragraph{Enrollment size.}
We repeat the evaluation with 8, 12, 16, 24 and 32 enrollment windows, on the participants who have enough windows for the largest size (\nStkNS{} of 70 for stress, so the 24-window value differs slightly from the main result). For stress, the gain over uniform fusion is \nSizesS{}. For craving, with sizes up to 24, it is \nSizesC{}. The gain is positive at every size and grows with the block.

\paragraph{Temperature.} The softmax temperature $\tau=0.15$ was chosen on validation participants and then fixed for both tasks. Fused AUC changes little for $\tau$ between 0.03 and 0.25: from \nTauLoS{} to \nTauHiS{} for stress and from \nTauLoC{} to \nTauHiC{} for craving.

Each step supports the claim. The best depth model is personal and stable on both tasks. The wearable orders the models because its errors are close to independent of theirs, as Proposition~1 requires, while a depth-only reference shares their errors. Its weights
recover \nOracleShareS{} and \nOracleShareC{} of what true labels would give, and another person's weights; a single model and one weighting for everyone all do worse. Fitting a model to each person
breaks the deployment setting and still does not beat \textsc{Warrant} significantly. The gain holds at every enrollment size and across temperatures, and it survives a wearable weakened to an AUC of about \nBreakEvenS{} for stress and \nBreakEvenC{} for craving.

\section{Deployment-Facing Evaluations}
\label{sec:supp-deploy}

\paragraph{Why these protocols.}
The intended use is a fixed room camera in a care setting, which matches our recording setup. A
deployed system would enroll on one short block and would report at a coarser unit than a
30\,s window. The onboarding and block-level evaluations below follow from this; the overlap
control belongs to the main protocol.

\paragraph{Overlap control.}
With a 15\,s stride, a scored window can share 15\,s with an enrollment window. Enrollment reads
no labels, so this cannot leak a label, but the weights are then chosen on moments close to the
ones that are scored. We repeat the main
protocol and score only the windows whose 30\,s span touches no enrollment window, \nKeptS{} of
the scored windows for stress and \nKeptC{} for craving. The gain over uniform fusion is
\nGapGainS{} \nGapGainCIS{} for stress and \nGapGainC{} \nGapGainCIC{} for craving.

\paragraph{Onboarding block.}
Enrollment is the first four windows of the participant's first rest block and the first four
windows of one stress block, about two minutes in total. Both blocks are then removed, so no
scored window belongs to an enrollment task, and every remaining block is scored. With negative
recall as the stressor, the stress gain over uniform fusion is \nOnbGainS{} \nOnbGainCIS{}. With
serial subtraction it is \nOnbArithGainS{} \nOnbArithGainCIS{}. Averaged over all four stressors,
it is \nOnbMeanGainS{} \nOnbMeanGainCIS{}; the passive video and Stroop blocks give no gain. Eight
windows from two tasks are a much smaller sample than the 24 windows of the main protocol, and
the gain is about half as large. For craving, the gain is \nOnbGainC{} \nOnbGainCIC{}. Craving is
rated once per block, so two blocks give the weights a single contrast.

\paragraph{Block-level scores.}
\Cref{tab:blocks} scores one value per task block, the mean of the block's scored windows.
Averaging helps \textsc{Warrant} and does not help the distillation methods, whose errors persist
across a block. Per block, \textsc{Warrant} is ahead of uniform fusion by \nBlockGainS{}
\nBlockGainCIS{} for stress. A participant has five to seven blocks, so a per-participant block
AUC is coarse, and we report it as a supporting analysis.

\begin{table}[t]
  \centering
  \footnotesize
  \setlength{\tabcolsep}{4pt}
  \begin{tabular}{lcccc}
    \toprule
     & \multicolumn{2}{c}{\textbf{Stress}} & \multicolumn{2}{c}{\textbf{Craving}} \\
    \cmidrule(lr){2-3}\cmidrule(lr){4-5}
    \textbf{Method} & window & block & window & block \\
    \midrule
    mean-KD & 0.631 & 0.635$^{*}$ & 0.687 & 0.694$^{*}$ \\
    MTKD-AR & 0.631 & 0.635$^{*}$ & 0.686 & 0.693$^{*}$ \\
    DATW & 0.619 & 0.627$^{*}$ & 0.695 & 0.703$^{*}$ \\
    COMODO & 0.627 & 0.597$^{*}$ & 0.677 & 0.658$^{*}$ \\
    MT-PKDOT & 0.632 & 0.612$^{*}$ & 0.745 & 0.733$^{*}$ \\
    ThermaStrain & 0.622 & 0.587$^{*}$ & 0.710 & 0.706$^{*}$ \\
    Mean probability & 0.665 & 0.688$^{*}$ & 0.819 & 0.850 \\
    Uniform rank fusion & 0.677 & 0.720$^{*}$ & 0.790 & 0.821 \\
    \textbf{\textsc{Warrant}} & 0.749 & 0.803 & 0.847 & 0.878 \\
    \bottomrule
  \end{tabular}
  \caption{\textbf{Per-window and per-block AUC.} A block's score is the mean of its scored windows (random enrollment draws, main protocol). An asterisk marks a block-level 95\% interval of \textsc{Warrant} minus the row that excludes zero.}
  \label{tab:blocks}
\end{table}

\section{Label Checks}
\label{sec:supp-labels}

\paragraph{Task order.}
Rest blocks come first, and stress blocks follow in a fixed sequence. This is deliberate.
Physiological responses to a stressor, including skin temperature changes, persist for several
minutes \cite{herborn2015skin}, so a rest block placed after a stressor would carry residual stress. Related protocols use the same order \cite{brouwer2014sing,iqbal2022stress}, and no interfering activity such as a questionnaire takes place in the 15 minutes before the stress tasks \cite{goodman2017meta}. The craving rating that participants with OUD give after each block is a single response, not a questionnaire.

\paragraph{Physiological manipulation check.}
The wristband also records electrodermal activity and heart rate, which no model in this paper
uses. \Cref{tab:physiology} compares each stress task with the participant's rest blocks, after
dropping the seconds with the most wrist motion. Skin-conductance level and the rate of
skin-conductance responses are higher in negative recall, serial subtraction, and Stroop. They are
also higher in serial subtraction than in counting aloud, two tasks that both involve speaking.
Because rest comes first, a slow upward drift could raise the level on its own. The response rate
counts discrete responses and does not depend on the level; for the three active tasks it is also
higher than in a calm nature video shown just before the stress tasks. The passive stress video raises the
level but not the response rate. Heart rate does not separate the conditions.

\begin{table}[t]
  \centering
  \footnotesize
  \setlength{\tabcolsep}{4pt}
  \begin{tabular}{lcccc}
    \toprule
    \textbf{Contrast} & $n$ & EDA level & SCR rate & heart rate \\
    \midrule
    Negative recall vs.\ rest & 68 & $+0.78$$^{*}$ & $+0.67$$^{*}$ & $+0.10$ \\
    Serial subtraction vs.\ rest & 61 & $+0.79$$^{*}$ & $+0.71$$^{*}$ & $+0.04$ \\
    Stroop vs.\ rest & 25 & $+0.95$$^{*}$ & $+0.74$$^{*}$ & $-0.07$ \\
    Stress video vs.\ rest & 70 & $+0.79$$^{*}$ & $+0.07$ & $-0.01$ \\
    Subtraction vs.\ counting aloud & 61 & $+0.69$$^{*}$ & $+0.56$$^{*}$ & $-0.00$ \\
    \bottomrule
  \end{tabular}
  \caption{\textbf{Physiological manipulation check.} $n$: participants with usable recordings of both conditions in the contrast; participants could decline any task (main paper, Sec.~3), so $n$ differs across rows. Effect size $r$ of a within-participant Wilcoxon signed-rank test on wrist electrodermal activity (EDA) level, skin-conductance response (SCR) rate and heart rate. An asterisk marks $p<0.05$ after Holm correction over all tests. These signals are not used by any model in the paper.}
  \label{tab:physiology}
\end{table}

\paragraph{Matched contrast.}
Counting aloud (rest) and serial subtraction (stress) both involve continuous speech while
standing. Scored only on the windows of these two tasks, for the \nMatchedN{} participants who
have both, \textsc{Warrant} reaches \nMatchedW{} AUC and uniform fusion \nMatchedU{}. The gain of
\textsc{Warrant} over uniform fusion is
\nMatchedGain{} \nMatchedGainCI{}. The depth models therefore separate stress from rest when
speaking is held equal.

\section{Cohort, Apparatus and Depth Streams}
\label{sec:supp-cohort}

\paragraph{Why a cohort of this size.}
Assembling this corpus required recruiting from a clinical population, scheduling visits around
medication status, recording synchronized depth video and wrist physiology, eliciting stress
under a controlled protocol, and obtaining craving self-reports tied to known intervals.
Recruitment and retention in opioid-use research are constrained by stigma and confidentiality,
study burden, transport and scheduling, and unstable contact information
\cite{neale2018improving}. Related wearable studies in opioid settings report cohorts of
comparable scale: 30 to 36 participants in opioid-administration and digital-biomarker work
\cite{carreiro2016wearable,gullapalli2021opitrack,chapman2022impact}, and 30 in a wearable
stress-and-craving study in treatment \cite{carreiro2020wearable}.

\paragraph{Apparatus.}
Sessions ran in a private room with only the participant and a trained experimenter present. Participants stood 8--12\,ft from a display presenting the task stimuli, with a fixed Intel RealSense D435i depth camera recording them throughout and an Empatica E4 wristband on each wrist sampling photoplethysmography, electrodermal activity, triaxial acceleration, and skin temperature. Only the depth stream and the wrist accelerometer are used by the models in this work. The wrist models read the accelerometer of the left hand.  No color video is used by the deployed system or by any stress or craving model; it serves only to supervise the depth-only person segmenter (main paper, Sec.~4).

\paragraph{Depth-only person segmenter.} The segmenter is a U-Net~\cite{ronneberger2015u} whose encoder is an ImageNet-pretrained ResNet-34~\cite{he2016resnet} adapted to one input channel. It reads one $224\times224$ depth frame, scaled so that the 2nd to 98th percentiles of its valid pixels span $[0,1]$, and predicts a person mask. Its targets are masks from YOLOv8~\cite{jocher2023ultralytics}
person boxes refined by SAM~2~\cite{ravi2025sam} on the color frames: 106{,}583 frames from 73 participants, keeping frames where SAM~2 returned a mask covering 1 to 70\% of the image, at most 300 per task block. It is trained on 67 participants with binary cross-entropy plus a recall-leaning Tversky term ($\alpha=0.3$, $\beta=0.7$); six other participants, including the three with the smallest masks, are held out. On 2{,}000 of their frames it reaches 0.845 IoU and 0.914 Dice against the SAM~2 masks. It sees no stress or craving label, so, like YOLO and SAM~2, it is trained once across participants rather than per fold. On the 22{,}188 frames from 21 participants, where the color pipeline found no person, it returns a mask of valid size on 99.1\% of them.

\paragraph{Masks and windows.} A mask is valid when it covers 1 to 70\% of the frame; otherwise the last valid mask is carried forward for at most 15 frames (3\,s), and after that the frame counts as missing. Windows last 30\,s (150 frames at 5\,Hz) with a 15\,s stride. A window is kept when at most 25\% of its frames are missing, at least half have their own mask, no mask is older than 15 frames, and the mask area does not jump sharply between frames; 3{,}808 windows from 71 participants pass.

\paragraph{Depth streams.} The masked stream is the depth frame multiplied by the mask, with the background set to zero. The motion stream is the signed difference between consecutive masked frames at 5\,Hz (main paper, Fig.~2). Each window is scaled to $[0,1]$ by the 2nd and 98th percentiles of its nonzero values (for motion, symmetrically, so that zero motion maps to 0.5), copied to three channels and normalized with each encoder's own mean and standard deviation. Frames enter at $224\times224$, resized where an encoder expects another size and ViTPose~\cite{xu2022vitpose} receives the masked frame cropped to the person's box. 

\paragraph{Frame sampling.}
Consecutive frames in a 30\,s window are highly redundant. All 150 frames are embedded, and the temporal head reads 75 uniformly spaced embeddings, following the sparse uniform sampling of temporal segment networks~\cite{wang2016tsn} rather than selecting frames by content~\cite{zhao2008keyframe,ding2025frameselection}. Uniform sampling bounds the gap between kept frames and does not depend on what the window shows.

\paragraph{Per-participant centering.} Both sensors use the same transform: subtract a per-participant offset estimated from that person’s 24-window enrollment block, the same unlabeled windows that set \textsc{Warrant}’s weights, so enrollment takes about six minutes in total. It reads no label and no fold. On depth, we first subtract each participant’s offset and then compute each feature’s standard deviation on the centered values, so both the offset and the scale reflect variation within a person, not differences between people. For the wrist models, adding each participant's change score from their baseline as extra input channels~\cite{xiao2025human,sharma2022psychophysiological} validated best for stress, and centering alone for craving.

\section{Depth Model Selection}
\label{sec:supp-depth}

We evaluate ten frozen encoders in three families, grouped by pretraining objective: general visual (SigLIP~2~\cite{tschannen2025siglip2}, DINOv2~\cite{oquab2024dinov2},
DINOv3~\cite{simeoni2025dinov3}, PE-Core~\cite{bolya2025perception}, ResNet-18 and
ResNet-50~\cite{he2016resnet}), human-centric (ViTPose~\cite{xu2022vitpose},
Sapiens~\cite{khirodkar2024sapiens}) and multimodal (ImageBind~\cite{girdhar2023imagebind}, Omnivore~\cite{girdhar2022omnivore}). \textsc{Warrant} fuses models, and models trained for different objectives tend to read different things from the same frames, so we take one encoder per family. The families are a design choice, not a hypothesis we test.

Each encoder has eight readouts: two depth streams by four temporal heads. Choosing the best readout and scoring it on the same folds would overstate its AUC, so selection is
nested. For each fold, the readout is chosen on the other folds and scored on that fold. The encoder with the highest nested AUC wins its family; ties go to the lower spread across folds.

Nesting changes the numbers but not the choice. Over the twenty encoder--task pairs, the best single readout overstates the nested AUC by up to 0.109 (SigLIP~2 on
craving: 0.640 against 0.531), and by zero only for the eight pairs where every fold picks the same readout. No family changes its winner (\cref{tab:backbone-selection}). The selected models are ResNet-50 (masked depth, transformer head), ViTPose (motion, attention pooling) and Omnivore (masked depth, attention pooling) for stress, and ResNet-18 (motion, attention pooling), ViTPose (motion, attention pooling) and Omnivore (masked depth, attentive recurrent head) for craving. Their held-out AUCs are in Table~2 of the main paper.

The gaps between families are smaller than their spread across folds, and validation ranks encoders only roughly: its rank correlation with test is $+0.60$ on stress and $+0.55$ on craving. Selecting the three encoders jointly by how well they fuse (all thirty one-per-family sets, uniform rank fusion, nested) returns the same set on craving but is unstable
on stress, where four of the five folds pick a different set. We therefore select each encoder on its own validation score.

The three depth models are the best-validated encoders of three different families, each chosen without access to the fold it is scored on. This paper does not rank encoders. Its claims concern how the selected models are combined, not which encoder is best.

\begin{table}[t]
\centering
\footnotesize
\setlength{\tabcolsep}{4pt}
\begin{tabular}{llcccc}
\toprule
Family & Encoder & Nested & Best & Infl. & Sw. \\
\midrule
\multicolumn{6}{l}{\emph{Stress}} \\
vision & \textbf{ResNet-50} & 0.688 & 0.688 & +0.000 & 0 \\
 & DINOv2 & 0.663 & 0.679 & +0.016 & 1 \\
 & DINOv3 & 0.660 & 0.672 & +0.012 & 1 \\
 & ResNet-18 & 0.652 & 0.652 & +0.000 & 0 \\
 & SigLIP~2 & 0.643 & 0.643 & +0.000 & 0 \\
 & PE-Core & 0.624 & 0.666 & +0.042 & 2 \\
pose & \textbf{ViTPose} & 0.667 & 0.667 & +0.000 & 0 \\
 & Sapiens & 0.555 & 0.606 & +0.050 & 2 \\
multimodal & \textbf{Omnivore} & 0.578 & 0.635 & +0.057 & 2 \\
 & ImageBind & 0.557 & 0.583 & +0.026 & 1 \\
\midrule
\multicolumn{6}{l}{\emph{Craving}} \\
vision & \textbf{ResNet-18} & 0.731 & 0.731 & +0.000 & 0 \\
 & ResNet-50 & 0.621 & 0.677 & +0.056 & 2 \\
 & DINOv3 & 0.605 & 0.636 & +0.031 & 1 \\
 & DINOv2 & 0.587 & 0.587 & +0.000 & 0 \\
 & PE-Core & 0.574 & 0.615 & +0.040 & 1 \\
 & SigLIP~2 & 0.531 & 0.640 & +0.109 & 3 \\
pose & \textbf{ViTPose} & 0.666 & 0.700 & +0.034 & 1 \\
 & Sapiens & 0.640 & 0.640 & +0.000 & 0 \\
multimodal & \textbf{Omnivore} & 0.680 & 0.680 & +0.000 & 0 \\
 & ImageBind & 0.513 & 0.569 & +0.056 & 2 \\
\bottomrule
\end{tabular}
\caption{\textbf{Depth encoder selection, validation only.} \emph{Nested}: leave-one-fold-out
value that decides the selection. \emph{Best}: best single readout on the same folds.
\emph{Infl.}: their difference. \emph{Sw.}: how many different readouts the leave-one-fold-out
passes chose. Selected encoders in bold.}
\label{tab:backbone-selection}
\end{table}

\section{Wrist Model Selection}
\label{sec:supp-wrist}

The wrist accelerometer is used only at enrollment, where it sets the weights, and to train the distillation baselines. By Proposition~1, it must agree with the state, but it
need not beat depth.

The candidates fall into three families: supervised models trained on our windows (an LSTM, a transformer and an MLP over window statistics), masked-reconstruction
pretraining (LIMU-BERT~\cite{xu2021limu}, trained from scratch or used frozen), and large pretrained wearable encoders
used frozen with a trained head (LIMU-BERT-X~\cite{xu2025experience}, NormWear~\cite{luo2026toward}, PRIMUS~\cite{das2025primus} and SLIP~\cite{chen2026learning}). We select one per family on participant-macro validation AUC; ties within $0.01$ go to the lower spread across folds.

Our wristband records only a three-axis accelerometer. Three of the five pretrained encoders expect six axes, the last three being gyroscope, and two expect gravity units. Their native windows are 1, 6, and 2.5\,s, against our 30\,s window. We give each encoder the three axes in gravity units and slice the gyroscope columns out of its input projection, so it keeps its pretrained accelerometer weights. Each encoder embeds its own native window, and the sub-window embeddings are averaged within each 30\,s window. No parameter is added or retrained.

 \Cref{tab:wearable-selection} reports the nested validation AUC for the wearable models.
On stress, every backbone keeps the same configuration in every fold, so nesting changes nothing, and each selected model leads its family. On craving the best single configuration overstates the nested value by up to 0.097 (LIMU-BERT-X: 0.792 against 0.695), so the highest single value is not the one selected. The nested values select the same six models as the rule above; two craving families are ties $\approx 0.01$ difference, foundation (PRIMUS 0.779, NormWear 0.772) and supervised (Transformer 0.733, LSTM 0.724), and the lower spread decided both. Selection used the seed-42. Averaged over three seeds, the selected models reach 0.853 to 0.896 held-out AUC on stress and 0.696 to 0.756 on craving (Table~2 of the main paper).

The wrist models are strong on stress and moderate on craving, above chance on both, and none was tuned on the participants it scores. Because \textsc{Warrant} uses the wearable only to rank the depth models, a moderate reference is enough: the gain persists under a much weaker reference (\cref{tab:noise}).

\begin{table}[h!]
\centering
\footnotesize
\setlength{\tabcolsep}{3pt}
\begin{tabular}{llcccc}
\toprule
Family & Backbone & Nested & Best & Infl. & Sw. \\
\midrule
\multicolumn{6}{l}{\emph{Stress}} \\
supervised & \textbf{LSTM} & 0.906 & 0.906 & +0.000 & 0 \\
 & Transformer & 0.860 & 0.860 & +0.000 & 0 \\
 & MLP & 0.776 & 0.776 & +0.000 & 0 \\
masked & \textbf{LIMU-BERT (scratch)} & 0.901 & 0.901 & +0.000 & 0 \\
 & LIMU-BERT (frozen) & 0.868 & 0.868 & +0.000 & 0 \\
 & LIMU-BERT-X (frozen) & 0.863 & 0.863 & +0.000 & 0 \\
foundation & \textbf{PRIMUS (frozen)} & 0.876 & 0.876 & +0.000 & 0 \\
 & NormWear (frozen) & 0.795 & 0.795 & +0.000 & 0 \\
 & SLIP (frozen) & 0.788 & 0.788 & +0.000 & 0 \\
\midrule
\multicolumn{6}{l}{\emph{Craving}} \\
supervised & \textbf{Transformer} & 0.733 & 0.770 & +0.037 & 1 \\
 & LSTM & 0.724 & 0.724 & +0.000 & 0 \\
 & MLP & 0.700 & 0.728 & +0.028 & 1 \\
masked & \textbf{LIMU-BERT (scratch)} & 0.787 & 0.787 & +0.000 & 0 \\
 & LIMU-BERT (frozen) & 0.702 & 0.729 & +0.027 & 1 \\
 & LIMU-BERT-X (frozen) & 0.695 & 0.792 & +0.097 & 2 \\
foundation & PRIMUS (frozen) & 0.779 & 0.779 & +0.000 & 0 \\
 & \textbf{NormWear (frozen)} & 0.772 & 0.789 & +0.016 & 1 \\
 & SLIP (frozen) & 0.601 & 0.637 & +0.036 & 1 \\
\bottomrule
\end{tabular}
\caption{\textbf{Wrist model selection, validation only.} As \cref{tab:backbone-selection}, over each backbone's configurations (per-participant reference, and head size where varied). \emph{Nested}: leave-one-fold-out validation AUC. \emph{Best}: best single configuration on the same folds. \emph{Infl.}: their difference. \emph{Sw.}: how many different configurations the leave-one-fold-out passes chose. Values within $0.01$ are tied and the lower spread across folds wins. Selected models in bold, from the seed-42 runs; their held-out AUC over three seeds is Table~2 of the main paper.}
\label{tab:wearable-selection}
\end{table}

\section{Extended Related work}
A sensor that is available while a model is built but not once it is deployed is privileged information \cite{vapnik2009new}. Any method that uses one has to decide what to ask it for. The literature asks it for labels or for representations. We ask it which deployed model to trust for each person. This section places that choice within prior work.

\paragraph{Learning with privileged information.}
Learning using privileged information \cite{vapnik2009new} trains with a signal that is missing at test time. Generalized distillation \cite{lopezpaz2016unifying} made the teacher's soft predictions
the standard way to pass that signal on. In vision, the privileged signal is often another modality: depth features are hallucinated from RGB \cite{hoffman2016hallucination}, supervision is transferred
across modalities \cite{gupta2016crossmodal}, and depth and flow streams are distilled into an RGB action model \cite{garcia2018modality}. Privileged information can also control the student's uncertainty instead of its targets \cite{lambert2018heteroscedastic}. In every case, the sensor
shapes training. In ours, it is read once per person, after training, and the deployed models never change.

\paragraph{Multi-teacher and cross-modal distillation.}
Knowledge distillation \cite{hinton2015distilling} trains a student to reproduce a teacher's temperature-softened outputs. Multi-teacher methods differ mainly in how they weight teachers: MTKD-AR by the agreement between each teacher and the student \cite{ullah2025improving}, and DATW by the product of teacher confidence and teacher--student discrepancy \cite{peng2026datw}. Other methods transfer representations instead of predictions. COMODO aligns an inertial encoder to a frozen video encoder without labels, against a queue of video embeddings, and keeps only the
inertial encoder at inference \cite{chen2026comodo}. MT-PKDOT transports the structure of several teachers' representations with optimal transport and selects teachers to limit negative transfer
\cite{aslam2024mtpkdot}. ThermaStrain co-trains a thermal camera with a wrist electrodermal sensor for stress \cite{xiao2023thermastrain}, the closest setting to ours. These six methods are our distillation baselines. All six use the same three wrist models as teachers and the same three frozen depth models as
students. Each depth model gets its own adapter, the three adapted representations are averaged, and one classifier reads the average; only the published training objective changes from method to method. MTKD-AR and DATW weight teachers by the cosine between logit vectors, which is not defined for two classes: logits are fixed only up to a constant, so every centered two-class logit vector lies on one axis and the cosine is $\pm1$. We take the cosine on probabilities instead, which keeps the weights graded. 
As a control, we also train the same student without any teacher (main paper); none improves on it beyond noise, so in our setting the teacher adds little as a training signal.

\paragraph{Combining predictors.}
The prior works which focus on ensembling or combining different predictor models can follow fixed rules like average probabilities or ranks \cite{kittler1998combining,ho1994decision}, and reciprocal rank fusion combines rankings whose score scales differ \cite{cormack2009rrf}. Stacking learns the combination from labeled data \cite{wolpert1992stacked}. Dynamic classifier selection estimates each model's competence near a query, from local accuracy \cite{woods1997ola}, from oracle agreement among neighbors \cite{ko2008knora} or with a learned meta-model \cite{cruz2015metades}; we use the DESlib implementations \cite{cruz2020deslib}. A second line estimates accuracy from unlabeled data, through agreement between classifiers \cite{platanios2014estimating,baek2022agreement}
or confidence thresholds \cite{garg2022atc}. Unsupervised ensembles weight predictors from the covariance of their outputs alone \cite{dawid1979maximum,parisi2014ranking,ahsen2019unsupervised}.
They assume that the predictors' errors are conditionally independent given the class, the same assumption behind co-training \cite{blum1998cotraining}. Two things separate our setting. Competence here depends on the person, so estimates built from other participants' labels transfer poorly. And depth models that watch the same body make correlated errors, so they cannot rank one another; Proposition~1 shows why an independent second sensor is what such a ranking needs. Mixture-of-experts models also weight several predictors, but a gate trained with labels reads each
input \cite{jacobs1991adaptive}; our weights are fixed per person and set by a second sensor without labels. Weak-supervision label models combine noisy sources under the same conditional-independence assumption as Dawid--Skene \cite{ratner2017snorkel}.

\paragraph{Personalization.}
Transductive personalization adapts a model to an unseen person from that person's unlabeled data: by regressing classifier parameters from the person's data distribution \cite{sangineto2014we}, by reweighting training instances towards the person \cite{chu2017selective}, or by transfer learning on physiological signals \cite{zheng2016personalizing}. Each adapts one model. We choose among several frozen models and adapt none. A simpler form of personalization removes each person's baseline before learning. Standardizing within individuals neutralizes individual differences. In stress detection, this is a common remedy when working with signals like electrodermal responses \cite{benshakhar1985standardization} where per-subject normalization improves wearable stress detection \cite{lamichhane2017normalization,nkurikiyeyezu2020effect}, baseline
removal and stratified normalization do the same for EEG emotion recognition \cite{ahmed2023baseline,fdez2021stratified}, and invariance across people has been learned directly \cite{xiao2025human}. Our per-participant centering belongs to this family. Test-time adaptation updates a deployed model's parameters on unlabeled test data, for example by minimizing the entropy of its predictions \cite{wang2020tent}. It needs no second sensor but changes the model; we change only the weights over frozen models.

\paragraph{Wearable sensing of stress and craving.}
Wearable stress sensing is established, helped by standardized induction protocols \cite{wijsman2011towards,plarre2011continuous,schmidt2018wearable}, although wrist sensors lose accuracy outside the laboratory \cite{menghini2019stressing}. Craving has proven harder. Studies that infer self-reported craving from biosignals show feasibility
\cite{carreiro2020wearable,carreiro2024evaluation,gullapalli2019body}, but usually evaluate within a cohort, so generalization to new people is largely untested. Detecting opioid use events is easier,
because their pharmacological dynamics are more stable than a subjective state \cite{carreiro2016wearable,chapman2022impact,gullapalli2021opitrack}. A recent review attributes the slow progress to the lack of standardized datasets and subject-independent evaluation \cite{jeyadevan2024time}. Craving is also entangled with stress: stress exposure raises craving \cite{sinha2000psychological,fox2008enhanced,sinha2009modeling,sinha2024stress}, and the physiology of craving overlaps with stress \cite{weinstein1997imagery}. Inducing craving directly raises ethical concerns in this population \cite{anderson2018ethical}, so studies use validated stress induction and measure craving by self-report, as ours does. Wearables also carry their own burden: they collect data only while worn \cite{merrill2022feasibility}, and users worry about the data they collect \cite{motti2015users,zhang2025survey}.

\paragraph{Stress and craving datasets.} Public multimodal stress datasets pair physiology with video of the face or upper body. SWELL-KW records office workers at a desk, with body posture from a Kinect, facial video and physiology \cite{koldijk2014swell}. UBFC-Phys records color video of the face and wrist physiology during a social stress protocol \cite{sabour2021ubfc}. StressID records facial video, audio and physiology during guided stress tasks \cite{chaptoukaev2023stressid}. All three are recorded at close range, none records full-body depth of a person at room scale, and none labels craving (Table~1 of the main paper). Craving studies with wearables collect their own data and do not release video \cite{carreiro2020wearable,gullapalli2019body}.

\paragraph{Contactless and depth sensing of internal state.} Body posture and movement carry affect, and their automatic recognition has a long history~\cite{kleinsmith2012affective}. We target induced stress and self-reported craving rather than expressed emotion, read from depth at room scale. Stress changes body movement, raising self-directed micro-movements \cite{troisi2002displacement} and reducing whole-body motion \cite{richer2024machine}. Such cues have been read from video and depth \cite{giakoumis2012using,aigrain2015person}, and depth resolves breathing at close range \cite{shan2020respiratory}. Contactless sensing already supports care in hospitals and on inpatient
mental-health wards \cite{haque2020illuminating,ndebele2023noncontact}. Depth is preferred there because it records shape and distance but no color or texture, so personal information that is visible in RGB video, such as appearance and clothing, is not captured, and identity is harder to recover \cite{mucha2022beyond}. Low resolution reduces it further \cite{chou2018privacy}. Depth is not anonymous by construction: body shape in RGB-D supports re-identification \cite{barbosa2012rgbdreid}, as wrist accelerometry does \cite{saleheen2021wristprint}. This is why the corpus is released only under a data-use agreement. We work with free behavior at 8--12\,ft, where breathing is not visible, and we found no prior depth
work on craving.

\section{Baselines, Tuning and Reproducibility}
\label{sec:supp-impl}

\paragraph{Shared components.} Every method in the main comparison uses the same folds,
participants, participant-centered depth features, enrollment draws, and scored windows. The three depth models (a frozen encoder and a trained temporal head) are trained once per seed and shared by every ensemble rule, both unsupervised methods and \textsc{Warrant}. Only the distillation methods and their no-teacher control train network parameters; stacking and the dynamic-selection methods fit small models on the validation participants.

\paragraph{Depth and wrist models.} To limit cost, hyperparameters were searched once, with the TPE sampler of Optuna~\cite{akiba2019optuna} on the inner validation split of the first fold, and reused for every other fold: 20 trials per encoder, depth stream and temporal head for the depth models, and 20 trials per wrist model on each task, followed for the wrist models by a small sweep of head sizes chosen on validation (\cref{tab:wearable-selection}). The validation participants of that fold fall in other folds' test sets, so the shared hyperparameters saw some of them, although no checkpoint did; this applies equally to every method in the comparison, and all differences are paired. The search spaces are in the released training code. The depth heads and the stress wrist models average weights over the validation-loss valley (SWAD~\cite{cha2021swad}); the craving wrist models keep the epoch with the best participant-macro validation AUC, because their validation loss rises from the first epoch. Seed 42 runs the search; seeds 43 and 44 retrain the selected configuration, each with a different weight initialization.

\paragraph{Distillation baselines.} We compare six distillation methods within a common
teacher--student architecture, using the same three wrist teachers and the same three frozen depth models as students. Each depth model has a trainable low-rank adapter; the three adapted representations are averaged and read by one classifier. This common architecture isolates the distillation objective, apart from the components a method requires (ThermaStrain's teacher adapters, COMODO's projection heads and linear probe). MTKD-AR and DATW compute their teacher weights from cosines between class probabilities, since cosines between two-class logits are $\pm1$. All methods share the optimizer and the SWAD checkpoint rule on validation loss, and are trained with three seeds; every setting is listed in the released code. The no-teacher control
is the mean-KD student with the distillation weight set to zero.

\paragraph{Rules without tuning.} The fixed rules, SUMMA and Dawid--Skene have no tuned hyperparameters; Dawid--Skene binarizes each model at its enrollment median and runs 50 EM iterations. The dynamic-selection methods use DESlib~\cite{cruz2020deslib} with its default neighborhood of seven validation windows, and stacking uses logistic regression with the default regularization of scikit-learn. \textsc{Warrant} has one hyperparameter, the softmax temperature, $\tau=0.15$, which was selected for both tasks on validation participants; results change little for $\tau$ between 0.03 and 0.25 (\cref{sec:supp-tests-design}).

\paragraph{Code and data.} The evaluation and training code with every search space, and the held-out per-window scores of the three selected depth and wrist models per task and of every distillation method and the no-teacher control, for every reported fold and seed, keyed by pseudonymous participant codes will be released.

\end{document}